\documentclass[10pt,twocolumn,letterpaper]{article}

\ifdefined\directlua\usepackage[T1]{fontenc}\fi

 \usepackage[pagenumbers]{cvpr} 

\newcommand{\todo}[1]{{\color{red}#1}}
\newcommand{\TODO}[1]{\textbf{\color{red}[TODO: #1]}}

\renewcommand{\TODO}[1]{}
\renewcommand{\todo}[1]{}

\usepackage{microtype}

\renewcommand{\paragraph}[1]{\vspace{.5em}\noindent\textbf{#1.}}

\usepackage[off]{sentencecolors}

\definecolor{cvprblue}{rgb}{0.21,0.49,0.74}
\usepackage[pagebackref,breaklinks,colorlinks,allcolors=cvprblue]{hyperref}

\usepackage{placeins}

\def\confName{CVPR}
\def\confYear{2027}

\title{\emph{Depth} beats \emph{Breadth}: Rethinking Data Curation for SSL}

\author{
Nick Lechtenb\"{o}rger$^{1,2,*}$ \quad
Peter Hirsch$^{1,2,*}$ \quad
Lisa Mais$^{1,2,3,\#}$ \quad
Dagmar Kainmueller$^{1,2,3,\#}$\\[0.6em]
$^{1}$MDC Berlin,
$^{2}$Helmholtz Imaging,\\
$^{3}$Digital Engineering Faculty of the University of Potsdam\\[0.3em]
{\tt\small \{nick.lechtenboerger, peter.hirsch, lisa.mais, dagmar.kainmueller\}@mdc-berlin.de}
\\[0.3em]
{\small $^{*}$Equal contribution \quad $^{\#}$Equal supervision \quad $^{*,\#}$Author order may be adjusted for individual use}
}

\usepackage[arxiv,continuecounters]{buildmodes}  

\begin{document}
\newcommand{\dagmar}[1]{\textcolor{red}{#1}}

\twocolumn[{%
\renewcommand\twocolumn[1][]{#1}%
\maketitle
\begin{center}
  \centering
  \captionsetup{type=figure}
  \includegraphics[width=\textwidth]{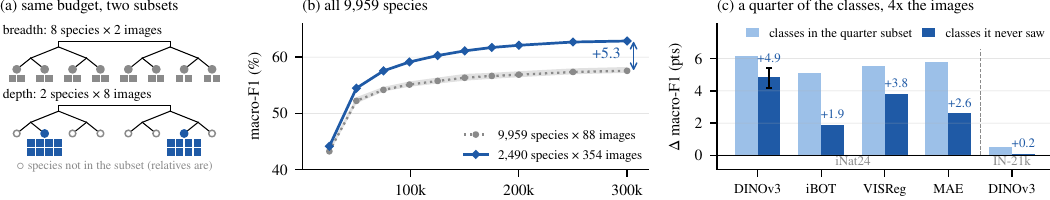}
  \captionof{figure}{\textbf{At a fixed budget of unique training images, more images of fewer classes yield better features than fewer images of more classes, \textit{also for the classes left out}, across SSL paradigms} on iNat24 species and ImageNet-21K classes.
  (a)~At fixed image budget, a training subset of iNat24 can spread its images over many species (\textbf{breadth}) or concentrate them in fewer species with more images each (\textbf{depth}); the species left out keep close relatives in the subset.
  (b)~DINOv3 on iNat24: macro-F1 on all 9,959 species over training, for the \textit{balanced-all} subset (9,959 species $\times$ 88 images; band: range over three runs) and the \textit{quarter} subset (2,490 species $\times$ 354 images).
  The \textit{balanced-all} run never catches up. (c)~\textit{quarter} $-$ \textit{balanced-all} macro-F1 (points) on the classes in the \textit{quarter} subset and on classes it never saw, for four architectures on iNat24 (error bar: range over three \textit{balanced-all} DINOv3 runs) and for DINOv3 on ImageNet-21K-P (\textit{quarter-small} $-$ \textit{balanced-all-small}).
  Linear probe; protocol in \cref{sec:experimental_setup}.}
  \label{fig:teaser}
\end{center}%

}]
\begin{abstract}
Self-supervised learning (SSL) models have demonstrated strong generalization capabilities, 
yet pre-training in specific target domains still yields considerable in-domain gains.
To this end, current data curation practices often aim to cover as many concepts as possible and to balance them.
In this work, we show that, once the coarse regions of a domain are covered, training on fewer concepts with more distinct samples per concept improves both downstream performance and generalization.
We conduct controlled experiments on dataset composition using iNaturalist 2024 and ImageNet-21K-P, leveraging their hierarchical class labels to estimate concept proximity.
Across four SSL architectures (DINOv3, VISReg, iBOT, and MAE), we consistently observe improvements when allocating more samples to fewer concepts at a fixed image budget, in-domain, on concepts left out of the training data, and on nearby natural image datasets, while on far out-of-domain data such as medical or satellite images both setups generalize equally.
Which concepts are included still matters: performance on unseen concepts depends on their proximity to related concepts represented in the training data.
Yet, if nearby regions of the concept space are sufficiently covered, depth beats breadth.
Moreover, despite the theoretically motivated preference for balanced data distributions under a hidden uniform cluster prior, we find that long-tailed distributions in themselves are often not detrimental in practice when compared with balanced counterparts of equivalent size and class coverage.
In some settings, they can even improve overall performance, as features learned from frequent classes may be sufficiently rich for rare classes to ``ride shotgun.''
Thus, when curating datasets for SSL, one should first cover the target domain coarsely, then go deep on a sparse set of concepts.
\end{abstract}

\vspace{-1em}
\section{Introduction}\label{sec:intro}

\textit{``How do I best compose a pre-training dataset for my domain?''}
Publicly available self-supervised learning (SSL) models trained on natural images often generalize reasonably to other data domains, but there are still significant gains to be made by pre-training in the target domain, \eg, in pathology~\cite{kang2023benchmarking,alber2026atlas}, radiology~\cite{azizi2021big,perezgarcia2025raddino,harsy2026nnfoundation}, and remote sensing~\cite{wang2023ssl4eo,simeoni2026dinov3,szwarcman2024prithvieo2,brown2025alphaearth}.
However, depending on the domain, collecting data can be costly, requiring specialized equipment, expertise, or substantial effort, and annotations are scarcer still.
Making the most of every collected sample is therefore essential, whether new data is recorded or an existing pool is curated.
Yet the question of how to compose such a dataset, \ie, how many concepts\footnote{With \emph{concept} we refer to a semantic entity recurring in various views across images. Class labels, albeit often biased by human arbitrariness, provide an actionable proxy for concepts. Note, species labels from biodiversity research stand out as systematic rather than human-biased.} from a  target domain to include and how many images to allocate to each, has rarely been studied in controlled experiments for vision SSL.

Current practice rests on three widely held general beliefs.
First, \emph{the more data the better}: performance in supervised and self-supervised vision models has been found to improve roughly log-linearly with the amount of pre-training data~\cite{sun2017revisiting,goyal2019scaling}.
%
Second, the data should be \emph{diverse}: a representation can only become invariant to variation it has seen, and thus domain-specific datasets are usually composed to cover known sources of variation, \eg, locations and landscape diversity in remote sensing~\cite{szwarcman2024prithvieo2,brown2025alphaearth}, disease types in pathology~\cite{alber2026atlas} and radiology~\cite{harsy2026nnfoundation}, and species in biodiversity research~\cite{vendrow2024inquire}.
%
Third, the data should be \emph{balanced}:
several widely used objectives impose a uniform prior over clusters onto the loss, \eg, through the Sinkhorn-Knopp algorithm~\cite{sinkhorn1967concerning,cuturi2013sk} in SwAV~\cite{caron2020swav} and DINOv2/v3~\cite{oquab2024dinov2,simeoni2026dinov3}.
\cite{assran2023hucp} showed that such a \emph{hidden uniform cluster prior} is also present in objectives without an explicit clustering step, such as SimCLR~\cite{chen2020simple} and VICReg~\cite{bardes2022vicreg}, and that it can degrade the learned features when the data violate it, \eg, under class imbalance.
Accordingly, state-of-the-art curation pipelines explicitly balance concepts, by capping the number of samples per concept~\cite{chuang2025meta} or via hierarchical clustering~\cite{vo2024clustering}, an approach adopted for DINOv2/3~\cite{oquab2024dinov2,simeoni2026dinov3}\todo{dinov2 doesnt cite but uses vo} and several domain-specific foundation models~\cite{chen2025pathology,lu2026scaling}.

For the particular case of image classification in a target domain, the \textit{diversity} belief postulates that training on more distinct concepts from that domain performs better in total in-domain.
However, respective prior evidence is scattered and partly conflicting.
Several works study the impact of diversity on supervised pre-training. \cite{huh2016imagenettransfer} find that at a fixed number of images, training on fewer ImageNet-1k classes with more images each yields on-par performance on natural image classification in different benchmark datasets.
Instead, \cite{zhang2023tradeoff} find that optimal training data composition follows a constant ratio between the number of classes and the number of images per class independent of training set size, implying that training on all available classes does not yield best performance in general. Conversely, \cite{ramanujan2023the} find that, at a fixed number of unique images, varying that ratio does not affect the robustness of downstream-fine-tuned models;
\cite{sbai2020} even find more classes with fewer images to work better for few-shot learning in-domain. Moving from supervised learning to CLIP, \cite{goyal2024scaling} find that the specific subset from a given pool of data that allows for most effective CLIP training depends on the available compute. 
And specifically for SSL, \cite{hammoud2024pretraining} find that adding images from more classes from the same domain to the training set hurts performance on a set of baseline training classes; similarly, \cite{cole2022} find that adding ``out-of-domain'' classes or corrupted images hurts in-domain performance; Instead, \cite{cole2022} also study the more-classes-vs-more-images-per-class trade-off in their Supplement, finding that at a fixed number of images, training on
 fewer classes yields better in-domain performance.
%

Prior evidence on the \textit{balancing} belief is similarly murky: 
SSL pre-training on long-tailed subsets of ImageNet has been found to perform on par with pre-training on balanced subsets with the same classes and a comparable number of images~\cite{kotar2021contrasting,kang2021balanced,liu2022robustssl}, 
whereas \cite{jiang2021selfdamaging} do find SSL to be vulnerable to long-tailed data. 
A range of works have aimed at tackling the \emph{hidden uniform cluster prior} through methodological means~\cite{assran2023hucp,govindarajan2024ppc,lin2023fassl,danish2026terrafm}, yet the reported gains are moderate and often not calibrated against seed noise. 
Alternatively, balancing may be achieved through unsupervised clustering in an off-the-shelf embedding space~\cite{vo2024clustering}; however, relevant works report only moderate in-domain gains~\cite{chen2025pathology}, compare the curated subset only against the full uncurated pool, so that balance and dataset size co-vary~\cite{lu2026scaling}, or do not report in-domain results~\cite{vo2024clustering}.
%
%

Many of the cited studies are small in scale, limited to few methods, ImageNet-1k- or CIFAR-sized data, or a single target dataset (see Suppl.~\cref{sec:ext_related} for an in-depth discussion). Furthermore, they differ in how they use the terms ``domain'' and ``diversity'', and thus in the specific generalization scenarios they consider; evaluation also differs in terms of the amount of fine-tuning employed; moreover, some works control for compute while others train until convergence, the latter being crucial for balancing question as rare classes are well-known to "catch up" later during training, when the gradients of the frequent classes become less dominant~\cite{francazi2023theoretical}. Altogether, this makes it hard to derive a clear picture from the current landscape of related works. 
%

In this work, we test the diversity and balancing beliefs systematically in a controlled way.
We compose pre-training subsets of iNaturalist 2024 (iNat24)~\cite{vendrow2024inquire} and ImageNet-21K-P~\cite{imagenet21k} using their class labels and taxonomies -- not a realistic SSL data curation scenario, but one in which concept \emph{coverage} (\ie, the selection of classes), \emph{depth} (\ie, the number of unique samples per class), and class balance can be controlled directly and independently and studied across a range of image budgets.
We train four SSL methods spanning self-distillation (DINOv3~\cite{simeoni2026dinov3}, iBOT~\cite{zhou2022image}), regularized joint embedding (VISReg~\cite{wu2026visreg}), and masked reconstruction (MAE~\cite{he2022masked}).
%
We train at least as long as necessary to extrapolate convergence behavior from learning curves.

Our results confirm that \emph{coverage comes first}: leaving out a region of concept space, \eg, all \emph{animals} in iNat24, strongly degrades performance on it, depending on how close the remaining training data is.
Given coverage, however, \emph{depth beats breadth}.
At a fixed image budget, fewer species with more images each consistently yield better features across SSL methods 
and the gain extends to the species the smaller subsets never saw
, although the balanced subset trained on them (\cref{tab:depth_classcount}). 
%
The gain carries over to nearby natural image datasets, but not to far out-of-domain data
(Suppl.~\cref{sec:ood}).

The same mechanism explains why balancing classes often does not help: A long-tailed set outperforms its balanced counterpart with the same classes and the same number of images (\cref{fig:lt_bins}), despite the hidden uniform cluster prior, likely because
frequent classes reach the depth needed to learn fine-grained features, and rare classes ``ride shotgun''.
Finally, \emph{repetition is no substitute for depth}: oversampling rare classes to balance the number of views per class substantially degrades performance -- what matters is distinct images per concept.

\noindent In summary, our contributions are:
\begin{itemize}
  \item A controlled study of dataset composition for SSL pre-training, spanning two datasets, four SSL methods, and compositions varying coverage, depth, and balance at fixed budgets.
  \item Evidence that, at a fixed budget, per-concept depth rather than the number of concepts drives representation quality, an effect that holds across four SSL objectives, where related single-method studies were inconclusive.
  \item Evidence that long-tailed composition is not detrimental in itself: in all our comparisons, it performs at least as well as class-balanced composition of matched size and class set, showing that the hidden uniform cluster prior has little practical impact in this regime, as earlier found for contrastive methods at smaller scale.
  \item Practical recommendations for composing domain-specific SSL pre-training sets: first cover the target domain coarsely, then go deep on a sparse set of concepts (\cref{sec:practice}).
\end{itemize}


\section{Setup to evaluate dataset composition}\label{sec:experimental_setup}

\begin{table*}[t]
\centering
\footnotesize
\caption{Pre-training subsets. Every row is a set of subsets compared with each other; classes get the same number of images up to one, except in the long-tailed subsets (range in brackets).
If necessary we also create matching size-controlled subsets, \eg, iNat24 full-small (2.25M). For reference: iNat24 full (4.81M) and ImageNet-21K-P full (11.06M).}
\label{tab:subsets}
\begin{tabular}{@{}lllr@{}}
\toprule
Question & Collection & Subsets (classes $\times$ images per class) & Images \\
\midrule
Depth vs breadth & iNat24 & \emph{balanced-all} (9,959 $\times$ 88) \;/\; \emph{half} (4,980 $\times$ 177) \;/\; \emph{quarter} (2,490 $\times$ 354) \;/\; 1,629 $\times$ 540 & 0.88M \\
 & ImageNet-21K-P & \emph{balanced-all-small} (10,450 $\times$ 88) \;/\; \emph{quarter-small} (2,612 $\times$ 352) & 0.92M \\
 & ImageNet-21K-P & \emph{balanced-all-large} (10,450 $\times$ 415) \;/\; \emph{half-large} (5,225 $\times$ 831) & 4.34M \\
\midrule
Concept space coverage & iNat24 & animals \;/\; plants-and-fungi & 2.56M \;/\; 2.25M \\
 & ImageNet-21K-P & \textit{man-made} (living world dropped) (4,889 classes) & 5.35M \\
\cmidrule(l){2-4}
 & iNat24 & plants-and-fungi + 1 image \;/\; 2\% \;/\; 10\% \;/\; 50\% of every animal species & \\
 & iNat24 & plants-and-fungi + 2\% budget \;/\; 10\% budget in 115--2,272 random species or one clade & \\
 & iNat24 & plants-and-fungi + all animals at 10\% of the samples & \\
\midrule
Class balance & iNat24 & long tail $\mathrm{IF}{=}500$ (9,959 $\times$ 1--550, eff.\ 205) \;/\; balanced-all (88) & 0.88M \\
 & ImageNet-21K-P & long tail $\mathrm{IF}{=}500$ (10,450 $\times$ 6--2,983, eff.\ 872) \;/\; balanced (415) & 4.34M \\
 & ImageNet-21K-P & long tail $\mathrm{IF}{=}2{,}500$ (10,450 $\times$ 1--2,981, eff.\ 883) \;/\; balanced (336) & 3.50M \\
\bottomrule
\end{tabular}
\end{table*}

\subsection{Datasets}\label{sec:datasets}
We draw pre-training subset datasets from two labeled image collections that differ in domain and in the shape of their label hierarchy, evaluate on held-out images of the same label spaces, and check transfer on outside image sets. 
We call the labels \emph{classes}; on iNaturalist they are species.

\textbf{iNaturalist.}
iNat24~\cite{vendrow2024inquire} contains 4.81M citizen-science photographs of 9,959 species of plants, animals, and fungi.
Each species is capped at 550 images (median 536, 10th percentile 313), so the collection is nearly balanced.
Every species is placed in the biological taxonomy with seven levels (kingdom, phylum, class, order, family, genus, species), so every class has the same depth.
iNat24 has no test split, so we evaluate on iNaturalist 2021 (iNat21)~\cite{vanhorn2021benchmarking}, whose 10,000 species include all 9,959 iNat24 species and which shares no image with iNat24 (iNat24 only contains observations from 2021--2023, iNat21 only up to 2020).
Its validation set (100k images, 10 per species) is our test set; its 2.69M training images are the fit set of the linear probe.
iNat24 lacks 41 iNat21 species due to taxonomic changes after 2020~\cite{vendrow2024inquire}; we evaluate on the 9,959 shared species.

\textbf{ImageNet.}
ImageNet-21K-P~\cite{imagenet21k} (Winter21 release)
contains 11.06M training images of 10,450 classes, with 451 to 2,997 images per class.
Its classes are WordNet synsets, so its hierarchy is the WordNet graph, in which classes lie between 3 and 18 levels below the root; it mixes animals, plants and man-made objects, its classes range from fine-grained to generic concepts, and 2,330 of them are ancestors of other classes.
Its validation set (50 images per class) is our test set.

\subsection{Controlled pre-training subsets}\label{sec:datset_comp}
Both collections are large enough to draw subsets for controlled composition.
We use labels to vary one property of a subset at a time: how many classes it contains, which regions of the concept space are covered, how evenly images are spread over its classes.
In particular:

\textbf{Varying the number of classes.}
To trade \emph{breadth} (number of classes) for \emph{depth} (number of distinct training images per class), we fix the number of images and change how many classes share them; within a subset every class gets the same number of images (up to one).
Every image is seen equally often during training, so the subsets differ only in how their images are spread over the classes.
We define a \textit{balanced-all} subset that contains all classes, and \textit{half} and \textit{quarter} subsets in which we successively halve the number of classes and double the number of distinct images per remaining class, drawn from the original dataset.

\textbf{Varying coverage.}
The label tree hierarchies let us also define higher-level concepts.
These serve as a proxy for how similar classes are to each other.
We call a node of the hierarchy together with all classes below it a \emph{region} of concept space; regions can be defined at any non-leaf level. 
 Coverage then describes which regions are how well represented.
To remove a region, we drop all classes under its node.
On iNat24 we split at the kingdom level into \emph{animals} and \emph{plants-and-fungi}.
Starting from the \emph{plants-and-fungi} subset, we then add animals back with varying degree, either spread over all 5,360 animal species 
or with the budget concentrated in fewer random species or the species of one clade (macro-moths, butterflies, all Lepidoptera, or songbirds). 
Note that these can also be interpreted as long-tailed data distributions.
We create analogous subsets for ImageNet-21K-P (see Suppl.~\cref{sec:subset_data_description}).

\textbf{Varying balance factor.}
To also investigate dataset composition for long-tailed data distributions, 
we pair long-tailed subsets with balanced subsets of the same classes and size.
They follow an exponential decay of class size with rank (cf.~\cite{Cui2019ClassBalancedLB}):
$
  n_i = \operatorname{round}\!\left( n_{\max} \cdot \mathrm{IF}^{-\frac{i}{C-1}} \right),
  \quad i = 0, \dots, C-1,
$
where $n_i$ is the number of images of the class at rank $i$, $C$ the number of classes, $n_{\max}$ the size of the head class, and the \emph{imbalance factor} $\mathrm{IF} = n_0 / n_{C-1}$ the ratio between head and tail.
Ranks are assigned to classes at random, so frequent and rare classes are interleaved over the label space instead of forming separate concepts.
On iNat24, $\mathrm{IF}=500$ gives 0.88M images of 9,959 species. For repeated runs, 
we redraw the rank-to-class mapping.
Its balanced counterpart has 88 images per species and is identical to the \textit{balanced-all} subset.
A long tail concentrates its images in its frequent classes; we measure this as images per \emph{effective} class, the subset size divided by the exponentiated entropy (i.e., the perplexity) of the class counts.
The iNat24 long tail has 205 images per effective species, 2.3$\times$ as many as \textit{balanced-all}.


\Cref{tab:subsets} lists subsets and their sizes.
Suppl.~\cref{sec:subset_data_description} shows the class distributions. Within a class, images are drawn at random from the corresponding training sets.
We refer to the original datasets as \emph{full iNat24} and \emph{full ImageNet-21K-P}.
The full datasets as well as all drawn subsets are trained on with the same recipe (see \cref{sec:architectures}).
Unless explicitly mentioned, subsets that we compare contain the same or a similar total number of images.

\subsection{SSL architectures}\label{sec:architectures}
To test if the effects of subset composition are tied to one training objective, we train four architectures that learn by different principles (all with ViT-B/16~\cite{dosovitskiy2021image}) from scratch on the same subsets, and repeat the main comparisons with each of them.
DINOv3~\cite{simeoni2026dinov3} and iBOT~\cite{zhou2022image} have self-distillation objectives where a student network predicts how a teacher -- i.e., an exponential moving average of the student -- assigns the image and its masked patches to a set of learned prototypes.
VISReg~\cite{wu2026visreg} uses a LeJEPA-style~\cite{balestriero2025lejepa} joint-embedding objective where it pulls the embeddings of crops of the same image together and regularizes their distribution over the batch towards an isotropic Gaussian.
MAE~\cite{he2022masked} reconstructs the pixels of masked patches from a single view, so it neither compares views of an image nor images within one batch with each other.
More details in Suppl.~\cref{sec:ext_ssl_arch}.

\subsection{Evaluation measures}\label{sec:evaluation_measurse}
Our main evaluation measure is a linear probe on the frozen CLS features, z-scored with the fit-set mean and standard deviation; its hyperparameters are chosen on a held-out part of the fit set.
$k$-NN results
are reported in the supplement.
We report macro-F1 (see Suppl.~\cref{sec:ext_eval_desc} for further details). Due to rounding, reported relative gaps between the runs in the following tables might not match by $\pm 0.1$.


\section{Results and analysis}\label{sec:results}

\subsection{Depth beats breadth} 
\label{sec:num_classes}

\begin{table}[t]
\centering
\footnotesize
\setlength{\tabcolsep}{3pt}
\caption{\textbf{Impact of varying the number of classes at fixed budget.}
Macro-F1 (\%) on iNat21 val and ImageNet-21K-P val; small numbers: change over the \textit{balanced-all} subset of the same method and size.
\emph{Classes in every subset}: the classes of the block's smallest subset; \emph{classes only \textit{balanced-all} has seen}: all other classes.
DINOv3 and VISReg at each run's best checkpoint, iBOT and MAE at the end of their training schedules; $\pm$: std over three runs.
Checkpoints and runs in Suppl.~\cref{sec:ext_ssl_arch}.
}
\label{tab:depth_classcount}
\resizebox{\columnwidth}{!}{%
\begin{tabular}{lllll}
\toprule
 & & & & Classes only\\
 & & & Classes in & \textit{balanced-all}\\
Method & Subset & All classes & every subset & has seen\\
\midrule
\multicolumn{5}{@{}l}{\emph{iNat24, 0.88M images (9,959 / 2,490 / 4,979 species)}} \\
DINOv3 & \textit{balanced-all} & 57.6 & 57.6\,{\tiny$\pm$0.6} & 57.3\,{\tiny$\pm$0.6} \\
 & \textit{half} & 59.8\,{\tiny$+2.2$} & 59.8\,{\tiny$+2.2$} & 59.3\,{\tiny$+1.9$} \\
 & \textit{quarter} & \textbf{62.9}\,{\tiny$+5.2$} & \textbf{63.8}\,{\tiny$+6.2$} & \textbf{62.2}\,{\tiny$+4.9$} \\
\cmidrule(l){2-5}
iBOT & \textit{balanced-all} & 49.3 & 49.2 & 49.1 \\
 & \textit{half} & 51.0\,{\tiny$+1.7$} & 51.6\,{\tiny$+2.4$} & 50.2\,{\tiny$+1.1$} \\
 & \textit{quarter} & \textbf{52.0}\,{\tiny$+2.6$} & \textbf{54.3}\,{\tiny$+5.1$} & \textbf{51.0}\,{\tiny$+1.9$} \\
\cmidrule(l){2-5}
VISReg & \textit{balanced-all} & 52.1 & 52.0 & 51.8 \\
 & \textit{half} & 54.2\,{\tiny$+2.1$} & 54.7\,{\tiny$+2.7$} & 53.5\,{\tiny$+1.7$} \\
 & \textit{quarter} & \textbf{56.4}\,{\tiny$+4.3$} & \textbf{57.5}\,{\tiny$+5.5$} & \textbf{55.6}\,{\tiny$+3.8$} \\
\cmidrule(l){2-5}
MAE & \textit{balanced-all} & 42.8 & 42.9 & 42.5 \\
 & \textit{half} & 43.4\,{\tiny$+0.5$} & 44.2\,{\tiny$+1.3$} & 42.5\,{\tiny$0.0$} \\
 & \textit{quarter} & \textbf{46.2}\,{\tiny$+3.4$} & \textbf{48.7}\,{\tiny$+5.8$} & \textbf{45.1}\,{\tiny$+2.6$} \\
\midrule
\multicolumn{5}{@{}l}{\emph{ImageNet-21K-P, small, 0.92M images (10,450 / 2,612 / 7,838 classes)}} \\
DINOv3 & \textit{balanced-all} & 34.7 & 34.9 & 34.7 \\
 & \textit{quarter} & \textbf{35.0}\,{\tiny$+0.3$} & \textbf{35.4}\,{\tiny$+0.5$} & \textbf{34.9}\,{\tiny$+0.2$} \\
\midrule
\multicolumn{5}{@{}l}{\emph{ImageNet-21K-P, large, 4.34M images (10,450 / 5,225 / 5,225 classes)}} \\
DINOv3 & \textit{balanced-all} & 37.9 & 37.7 & \textbf{38.2} \\
 & \textit{half} & \textbf{38.0}\,{\tiny$+0.1$} & \textbf{38.0}\,{\tiny$+0.3$} & 38.0\,{\tiny$-0.1$} \\
\bottomrule
\end{tabular}
}
\end{table}


\textbf{Number of classes at a fixed budget.}
\Cref{tab:depth_classcount} (first block) shows consistent performance gains on iNat24 for all four methods when reducing the number of classes and giving each class more distinct images.
The \textit{quarter} subset gives the highest macro-F1: for DINOv3 $+5.2$ over the \textit{balanced-all} subset, with the \textit{half} subset in between ($+2.2$).
The advantage is not limited to the species the smaller subsets trained on.
On the 4,979 species that only the \textit{balanced-all} subset contains, the \textit{quarter} subset still leads by $+4.9$, although it never saw a single image of them and the \textit{balanced-all} subset saw 88 of each.
The gap grows with training and levels off after about 200k iterations (\cref{fig:teaser}b): \textit{quarter} $-$ \textit{balanced-all} is $+4.0$ at 99k, $+5.2$ at 200k and $+5.3$ at 300k iterations (mean of three \textit{balanced-all} runs), and $+5.2$ when every run is taken at its best checkpoint.

Batch composition does not explain the effect
(Suppl.~\cref{tab:batch_composition}): Packing same-species images together into species-grouped batches degrades performance of both \textit{balanced-all} and  \textit{quarter}, and vanilla halving or doubling the batch size of any model has little effect at a matched number of images seen. Thus the depth gain cannot be attributed to images of the same species meeting more abundantly in a batch. 
Furthermore, the depth gain also does not depend on the size of the evaluation fit set (Suppl.~\cref{sec:fit_size}), 
and the fewer-species subsets did not, by chance, pick "easier"
species: the \textit{balanced-all} model scores the species of the \textit{quarter} subset on par with the species only \textit{balanced-all} contains (\cref{tab:depth_classcount}). 

Contrastive learning theory~\cite{haochen2021provable,wang2022chaos} offers one possible explanation for why more images per class may help to form coherent clusters, but this can be at most part of the story because the same pattern holds for DINOv3, iBOT, VISReg, and MAE.
These methods employ diverse learning objectives, including one that does not use prototypes (VISReg) and one that does not compare pairs of images (MAE), which suggests that the gains are not specific to contrastive or clustering approaches. See Suppl.~\cref{sec:ext_ablations} for further discussion.
On ImageNet-21K-P we repeat the comparison at two sizes (\cref{tab:depth_classcount}, lower blocks).
At the same size as on iNat24, depth is beneficial, yet much less: $+0.3$ points when each run is taken at its best checkpoint, and $+0.2$ on the classes the \textit{quarter} subset never saw.
We attribute the lower gain on ImageNet-21K-P to its coarser and less systematic classes, which leave less room for a critical mass of consistent "fine-grained" features to emerge.
In line with this, ImageNet-21K-P is also less sensitive to dataset size: reducing it from 11.06M to 0.92M images (12$\times$ fewer) lowers macro-F1 only from 38.8 to 33.9, whereas reducing iNat24 from 4.81M to 0.88M images (5.5$\times$ fewer) lowers it from 68.5 to 55.1 (both at about 100k iterations). 


In Suppl.~\cref{sec:ood} we evaluate the \textit{balanced-all} and \textit{quarter} DINOv3 models on out-of-distribution data.
The gain carries over to natural images close to iNat24 (CUB, Pets and Dogs $+2.9$, Flowers $+1.8$), but not to far out-of-domain (OOD) sets such as medical, microscopy, satellite or galaxy images, where all models, even full iNat24, are within noise. 
In Suppl.~\cref{sec:segmentation} we assess semantic segmentation as additional downstream task, with consistent results: iNat24 DINOv3 \emph{quarter} leads by $+1.4$ mIoU on Pets and is on par with \emph{balanced-all} on PartImageNet.

\begin{figure}[t]
  \centering
  \includegraphics[width=\linewidth]{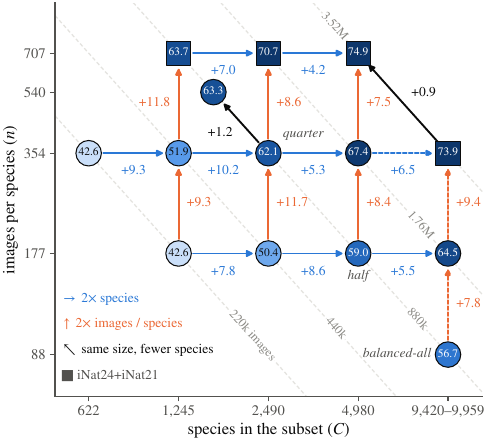}
  \caption{
    \textbf{Comparison of performance when varying both the number of images per species and the number of species.}
  iNat21 val macro-F1 of DINOv3 on iNat24 subsets that vary the number of species $C$ and the images per species $n$ independently, all compared at the same compute of 200k iterations (batch 4,096). Dashed lines connect subsets of equal size. \textit{balanced-all} point is the mean of three runs. 
  }
  \label{fig:design_plane}
\end{figure}

\textbf{Number of classes vs.\ subset size.}
Concentrating a fixed budget of images on fewer classes helps -- how far can it be pushed, and how much is concentration worth compared with more data?
To study this, we construct a comprehensive grid of iNat subsets that varies the number of species $C$ and the images per species $n$ independently, from 0.22M to 1.76M images (\cref{fig:design_plane}, all subsets at the same compute here, 200k iterations). Note, the grid contains additional subsets not listed in Table \ref{tab:subsets}. 
Depth beats breadth per fixed image budget, but increasing the overall corpus also improves performance. For example, doubling the corpus size from 0.44M to 0.88M images by doubling the number of species gives $+8.6$, while doubling the number of images per species gives $+11.7$. We observe this trend for all tested corpus sizes. At 0.88M images, iNat24 does not have enough unique images per species to find where the benefit of depth ends: the 1,629 $\times$ 540 subset almost matches the 9,959 $\times$ 177 subset, which has twice as many images. 
Additionally, with increasing dataset size the gap when halving the number of species and doubling the number of images per species increases from $+1.5$ to $+2.2$ and $+2.9$ at 0.44M, 0.88M, and 1.76M images, respectively. 
Only at 0.22M images do the two equal-sized subsets perform the same (42.6), indicating that at this size, reducing the number of species no longer leaves all concepts sufficiently covered.

\subsection{Coverage comes first, then depth}
\label{sec:coverage}

\begin{table}[t]
  \centering
  \footnotesize
    \caption{
    \textbf{Impact of removing concepts on different hierarchy levels, affecting coverage.}
    Change in macro-F1 (points) of a subset against a reference for DINOv3, averaged over the classes the subset keeps and over those it removed, respectively; 
    both averages come from one linear probe over all classes.
    First block: random classes dropped; deltas from absolute numbers in \cref{tab:depth_classcount}; 
    Second block: whole regions  of concept space dropped (extended table with absolute numbers in Suppl.~\cref{sec:extended_readd_exp}).
  }
  \label{tab:coverage}
  \setlength{\tabcolsep}{3pt}
  \resizebox{\columnwidth}{!}{%
  \begin{tabular}{@{}lllcc@{}}
  \toprule
   & & & \multicolumn{2}{c}{$\Delta$ macro-F1} \\
  \cmidrule(l){4-5} 
  Data & Subset & What is removed & on subset & on removed \\
  \midrule
  \multicolumn{5}{@{}l}{\emph{Random classes removed, close relatives stay in the subset}} \\
  \multicolumn{5}{@{}l}{\emph{(compared against the respective \textit{balanced-all}, same size)}} \\
  iNat24 & \textit{quarter} & 3/4 of species & $+6.2$ & $+4.9$  \\
  iNat24 & \textit{half}    & 1/2 of species & $+2.4$ & $+1.9$  \\
  IN-21k & \textit{quarter} & 3/4 of classes & $+0.5$ & $+0.2$  \\
  \midrule
  \multicolumn{5}{@{}l}{\emph{A whole region removed (compared against the respective full dataset)}} \\
  iNat24 & \textit{plants-and-fungi} & animals & $+1.6$ & $-13.0$ \\
  iNat24 & \textit{animals} & plants and fungi & $+0.2$ & $-14.8$ \\
  IN-21k & \textit{man-made} & living world & $+0.5$ & $-5.3$ \\
  \bottomrule
  \end{tabular}
  }
  \end{table}
In \cref{sec:num_classes} we've dropped classes randomly, effectively maintaining higher-level coverage of the domain's concept space. Does generalization to unseen classes break under systematic dropping of larger regions of concept space? 
In \cref{tab:coverage} we contrast randomly dropped classes with systematically dropping all classes belonging to the same higher-order concept.
When dropping iNat24 species randomly, 
most of these species keep a congener or a confamilial species in the smaller subsets (93\% for the \textit{half} subset, 88\% for the \textit{quarter} subset).
%
Removing a whole region, so that no close relative stays, does break generalization to unseen classes (\cref{tab:coverage}, second block).
For the \textit{plants-and-fungi} training subset, performance on the removed (animal) iNat24 species drops by 13.0 points while the kept (plants, fungi) change little compared to \emph{full iNat}.
And compared to a random subset of equal size (2.25M images, 99k iterations), \textit{plants-and-fungi} model performance drops by 7.2 points on the animal species and gains 6.5 points on the plants and fungi species, a similar gap, differently distributed.

\textbf{How much data does a new region need?}
As shown in the previous sections, given sufficient coverage of the overarching concept space, allocating more images to fewer concepts yields better representations.
Here, we ask how much depth is needed to introduce a new region effectively, such that the model is able to learn good generalizing features.
This question is particularly relevant when assembling datasets under a restricted collection budget, as well as for long-tailed data distributions, where entire groups of rare concepts may be poorly represented or absent.
We study this by adding animals back to the \textit{plants-and-fungi} subset, varying both the number of animal species covered and the number of images allocated to each (\cref{tab:drop_readd}).
Spreading the budget thinly across all 5,360 animal species does little for animal recognition: adding one image, 2\% or 10\% of every animal species leave the animal species within about one point of the subset without animals (48.1).
Only 50\% of every species, about 240 images each, helps ($+7.6$), but it still falls 5.4 points short of the \textit{full} collection.
Concentrating the same 10\% budget on fewer species helps more: about 450 images in each of 568 random species gain $+4.1$ points, whereas spreading it over 1,136 or 2,272 random species gains only $+2.4$ and $+2.8$, respectively (these two differ by less than the run-to-run spread).

Further analyses in Suppl.~\cref{sec:extended_readd_exp} examine how these results evolve across training checkpoints and taxonomic levels.
With longer training, the thin spread starts to help ($+3.3$ at 300k iterations) but never closes the gap -- the concentrated budgets remain well ahead ($+8.4$ and $+8.6$).
Which species receive the budget also matters: 568 macro-moth species gain $+6.5$ points, whereas 500 songbird species (Passerida) do not help ($-1.7$).
At 300k iterations, moths match the random species at the leaves (species $+8.6$ vs.\ $+8.4$), but gain only about half as much at higher levels (order $+2.8$ vs.\ $+6.6$), because they span a single order.
Suppl.~\cref{sec:ext_effK} studies which species to deepen at fixed coverage and depth.

These experiments point to the same principle discovered in \cref{sec:num_classes}: cover the coarse levels and go deep at the leaves.
This is particularly relevant when assembling a new dataset, since targeted collection can provide sufficient depth for newly introduced concepts.
When such targeted collection of new -- or rare -- concepts is not possible, as has been known~\cite{francazi2023theoretical}, longer training is vital to learn from rare concepts, although the gains are smaller than from learning under concentration. This may be especially relevant for long-tailed distributions, where tail classes are not well represented by the head classes.
We next turn to long-tailed distributions more generally.

\begin{table}[t]
  \centering\footnotesize\setlength{\tabcolsep}{3pt}
  \caption{\textbf{Comparing performance when re-adding animal images in different ways (iNat24, DINOv3).}
  All subsets start from the \textit{plants-and-fungi} subset (2.25M images) and add animal images back.
  \emph{Gain}: difference in macro-F1 on the 5,360 animal species of iNat21 val at the same number of
  iterations (99k, last block 300k).
  Images per species: mean over the added species.
  The 4,599 plant and fungus species barely move (78.0--79.2 at 99k, 83.3--84.1 at 300k; 77.1 for the full collection). Run-to-run spread $<0.5$.}
  \label{tab:drop_readd}
  \resizebox{\columnwidth}{!}{%
  \begin{tabular}{@{}lrrrr@{}}
  \toprule
   & Animal & Images per & \multicolumn{2}{c}{Animal species} \\
  \cmidrule(l){4-5}
  Animal species added & images & species & F1 & gain \\
  \midrule
  none (plants-and-fungi only) & 0 & 0 & 48.1 & -- \\
  \midrule
  \multicolumn{5}{@{}l}{\emph{51k animal images (2\%)}} \\
  all 5,360, spread & 51k & 9 & 47.1 & $-1.1$ \\
  115 random & 51k & 443 & 49.8 & $+1.7$ \\
  \midrule
  \multicolumn{5}{@{}l}{\emph{256k animal images (10\%)}} \\
  all 5,360, spread & 256k & 48 & 47.9 & $-0.2$ \\
  2,272 random & 256k & 113 & 50.9 & $+2.8$ \\
  1,136 random & 256k & 225 & 50.5 & $+2.4$ \\
  568 random & 256k & 451 & 52.3 & $+4.1$ \\
  \midrule
  \multicolumn{5}{@{}l}{\emph{Other amounts, spread over all 5,360 species}} \\
  1 image each & 5k & 1 & 48.0 & $-0.1$ \\
  50\% of each & 1.28M & 238 & 55.7 & $+7.6$ \\
  100\% (full iNat24) & 2.56M & 475 & 61.1 & $+13.0$ \\
  \midrule
  \multicolumn{5}{@{}l}{\emph{256k animal images, 300k iterations}} \\
  none & 0 & 0 & 52.3 & -- \\
  all 5,360, spread & 256k & 48 & 55.6 & $+3.3$ \\
  568 random & 256k & 451 & 60.7 & $+8.4$ \\
  568 macro-moths & 256k & 451 & 60.9 & $+8.6$ \\
  \bottomrule
  \end{tabular}
  }
\end{table}

\subsection{A long-tailed distribution is deep}
\label{sec:balance_lt}

Data distributions are often long-tailed: a few classes contain a lot of images, many classes contain few.
Objectives with a uniform prior over clusters, such as the Sinkhorn-Knopp~\cite{cuturi2013sk} step of DINOv3, are expected to suffer from such imbalanced data~\cite{assran2023hucp}, and current curation pipelines therefore seek to balance class distributions~\cite{xu2024metaclip,vo2024clustering}. 
However, the previous sections suggest the opposite: a long tail concentrates images in frequent classes, thereby making these classes deeper.
Here, we test this experimentally by comparing equal-sized subsets with different degrees of class balance.

\begin{figure}[t]
  \centering
  \includegraphics[width=\linewidth]{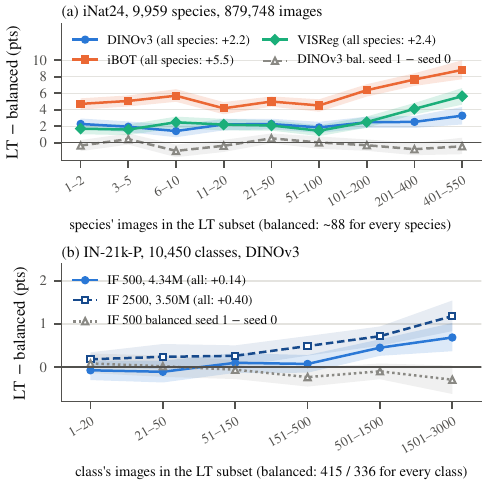}
  \caption{\textbf{Rare classes ride shotgun.} Per-class delta (long-tailed $-$ balanced) macro-F1 score (linear probe), 
  binned by the class's number of images in the long-tailed subset; both subsets have the same size and classes. Bands: 95\% class-bootstrap confidence interval; grey: balanced seed 1 $-$ seed 0, the run-to-run reference.
  (a)~iNat24, DINOv3 at 99k iterations, iBOT 110k, VISReg 123k: species with 1--2 images still gain 1.7--4.7 points over the balanced subset (\textasciitilde 88 images of every species); the most frequent species gain most.
  (b)~ImageNet-21K-P, DINOv3 at 98k, IF\,500 (4.34M images) and IF\,2,500 (3.50M): classes with up to 50 images are on par; the most frequent classes gain most.
  }
  \label{fig:lt_bins}
\end{figure}

\textbf{Is a long tail worse than a balanced subset?}
\Cref{fig:lt_bins} and Suppl.~\cref{sec:ext_lt_exp} show that, within the range we tested, long-tailed training data distributions are at least as effective as balanced ones over the same set of classes and with the same total number of images.
On iNat24, they are even significantly better: every long-tailed DINOv3 run outperforms every balanced run, by $+2.0$ points on average at 99k iterations and $+2.6$ points at 200k. 
The same pattern holds for iBOT ($+5.5$ points) and VISReg ($+2.4$ points), as well as for the LT--balanced pairs trained within a single kingdom: \emph{plants-and-fungi-lt} ($+1.4$ points) and \emph{animals-lt} ($+0.9$ points) on their respective species.
On ImageNet-21K-P, the long-tailed subsets perform on par with the balanced subsets ($+0.2$ at IF\,500, $+0.4$ at IF\,2,500, see Suppl.~\cref{sec:ext_lt_exp} for a discussion of the differences between the two datasets).

Rare classes in the long-tailed subset are recognized at least as well as by the balanced model.
On iNat24, species with only 1--2 images gain 1.7--4.7 points over the balanced model, which trained on about 88 images of each (DINOv3 $+2.3$, iBOT $+4.7$, VISReg $+1.7$), and the most frequent species gain most ($+3.3$ to $+8.8$).
On ImageNet-21K-P, classes with up to 50 images are on par (IF\,500: $-0.1$, within seed noise; IF\,2,500: $+0.2$), and the most frequent classes gain most ($+0.7$ and $+1.2$).
For DINOv3, a species' own image count matters little: the three long-tailed iNat24 runs drew the species frequencies independently, and across them the same species gains only about 0.1 macro-F1 per doubling of its own images (0.07 to 0.11 at 200k).
Thus the features learned from frequent species generalize well to their rare relatives.

\textbf{Should a long tail be rebalanced?}
In Suppl.~\cref{sec:oversampling} we investigate oversampling and re-weighting of tail classes.
Oversampling rare species so that all species are seen equally often keeps the distinct images but repeats the rare ones. It loses 8.0 points at 99k and 9.3 at 300k against the plain long tail, so repeating rare images does not substitute for more distinct ones. 
An oracle-based class-balancing tilt of the Sinkhorn-Knopp targets (each sample weighted by the inverse of its true class frequency, so that every class carries equal mass) leads slightly at 99k ($+1.3$ and $+0.5$ in two runs) but not at 300k ($0.0$ and $-1.2$).

\section{How to apply this in practice?}\label{sec:practice}

\subsection{Sampling deep, not broad, with hierarchical clustering}\label{sec:vo_deep}
Since large-scale pre-training datasets for SSL in practice do not come with labels, we test whether our insights carry over to curation with hierarchical clustering. We construct two different 0.88M-image subsets of full iNat24 using the hierarchical $k$-means~\cite{vo2024clustering} on embeddings of the off-the-shelf pre-trained DINOv3 ViT-L.
In one dataset we sample equally from the lowest-level clusters (mimicking \emph{balanced-all}), while in the other we sample from one quarter of the lowest-level clusters (mimicking \emph{quarter}), ensuring overall concept coverage by still balancing on higher cluster levels.
See Suppl.~\cref{sec:vo} for implementation details. 
We see the same pattern as before, where the deep \emph{quarter} run outperforms the \emph{balanced-all} run by $+4.2$ points at 200k iterations (60.1 vs.\ 56.0), with the gap growing over training.
With ground-truth class labels, the gap between \emph{balanced-all} and \emph{quarter} is $+5.2$ points at the same checkpoint (62.1 vs.\ 56.9). Unsupervised hierarchical clustering combined with deep sampling thus reproduces most of the labeled gain, which suggests that it can serve as a stand-in on real-world, unlabeled datasets.


\subsection{Further recommendations}\label{sec:recommendations}

\textbf{Collecting new data:} First, make sure each coarse region of the target domain is represented. Then choose a subset of concepts in each region and collect many distinct images of them, rather than a few images of every concept.
Concentrating does not replace more data, but for the same number of images it yields higher performance. 

\textbf{Upper limit of depth:} Concentrate the budget on fewer classes only as long as the left-out concepts have close\footnote{Note, on iNat24, we can attest that same-genus species are "close" in this sense; however, a general quantitative notion of "closeness" is lacking to date.} relatives among the kept ones. 
At 0.88M iNat24 images, the gain continues even when going down to 1,629 species with 540 images each. However, 
at 0.22M images, where the kept species can no longer sufficiently cover the rest, the positive effect vanishes (\cref{sec:num_classes}); and when a contiguous half of the overarching concept space is dropped, generalization breaks completely (\cref{sec:coverage}).


\textbf{Long-tailed datasets:} A long tail whose frequent concepts span the target domain needs no rebalancing. 
It is not worse than a balanced set of the same size and with the same concepts, and its rare concepts might even profit from features learned on their frequent relatives (\cref{sec:balance_lt}). Oversampling rare concepts degrades generalization performance.

\section{Conclusion}\label{sec:conclusion}

We explored SSL pre-training data composition, varying depth, coverage, and balance independently at fixed image budgets, on iNat24 and ImageNet-21K-P with four SSL methods spanning self-distillation, regularized joint embedding, and masked reconstruction.
We find that \emph{coverage comes first, then depth beats breadth}.
Leaving out a region of concept space degrades performance on it, but once the coarse regions of a domain are covered, concentrating the budget on fewer concepts with more distinct images each yields better features for all four methods, including on concepts never seen during pre-training and on nearby natural image datasets.
Our ablations attribute this gain to how the data is distributed across concepts rather than to repetition, batch composition, or the choice of concepts: 
depth lets the model learn fine-grained features that carry over to close relatives of the kept concepts.
The same mechanism explains why long-tailed data need not be rebalanced.
Up to an imbalance factor of 2,500, a long-tailed subset performs at least as well as a balanced one of the same size and concepts, despite the hidden uniform cluster prior: frequent concepts provide depth, and their rare relatives ride shotgun.
Our findings also transfer to label-free curation: balancing hierarchical clusters at a coarse level and sampling deep at the finest possible level reproduces most of the labeled gain, unlike the common practice of balancing all the way down.

The depth advantage is largest on fine-grained data; it is smaller on the coarser ImageNet-21K-P and absent under transfer to far out-of-domain data such as medical or satellite images.
All our models are ViT-B, thus a promising next step is to determine the critical depth per concept as a function of model and data scale.
Our preliminary prototype-spread analysis further suggests that the concepts which profit most from depth can be identified without labels, which could make depth allocation part of label-free curation.

For domains where every collected sample is costly, this suggests covering the target domain coarsely and then going deep on a sparse set of concepts.




\section*{LLM Usage Statement}\label{llm}
During the preparation of this work, the authors used Claude and ChatGPT to assist with improving the readability of the manuscript and generating code for data visualization and utility scripts. Everything was thoroughly reviewed, verified, and edited by the authors. LLMs were not used to formulate research hypotheses or generate synthetic data. The authors take full responsibility for the final content and integrity of this paper.

\section*{Acknowledgments} We thank Grégoire Montavon for inspiring discussions. This work was supported by the pilot project AqQua in the Helmholtz Foundation Model Initiative, and the German Research Foundation (DFG) Collaborative Research Center FONDA (SFB 1404, project no. 414984028).


{
    \small
    \bibliographystyle{ieeenat_fullname}
    \bibliography{main}
}

\clearpage

\appendix
\maketitlesupplementary

\renewcommand{\textfraction}{0.4}

\section{Extended related work}\label{sec:ext_related}




\paragraph{Depth vs. Breadth}
Diversity is often equated with the number of distinct classes or concepts, and at a fixed budget the evidence on this axis is mixed.
First, the question of depth vs. breadth has been studied for supervised training and transfer learning.
Huh \etal~\cite{huh2016imagenettransfer} investigate transfer learning capabilities based on ImageNet pretraining using AlexNet CNNs.
They found that at a fixed number of images, fewer classes with more images each transfer on par or slightly better.
Zhang \etal~\cite{zhang2023tradeoff} vary the number of classes and the number of images per class at a fixed dataset size and find the best supervised linear-probe transfer at an intermediate number of classes rather than with all of them, \eg, 100 to 500 instead of 1,000 ImageNet classes at 50K images; their theory predicts that the optimal number of classes grows with the square root of the dataset size, which they support empirically. 
Ramanujan \etal~\cite{ramanujan2023the} reach a similar conclusion for the effective robustness of fine-tuned models under distribution shift: at a fixed total of 60K images, four times fewer classes with four times more images each give the same effective robustness, and reducing per-class diversity threefold has no measurable effect.
Sbai \etal~\cite{sbai2020} reach the opposite conclusion for supervised few-shot classification: at a fixed annotation budget, the optimum lies at far more classes and fewer images per class than in standard benchmarks, and this choice matters more than the few-shot algorithm.
They attribute part of the gain to training a classifier with more classes, a mechanism that is absent in SSL.
All four studies are supervised and on relatively small pre-train corpora.
For SSL, Cole \etal~\cite{cole2022} spread 100k ImageNet images over 200, 500, or 1,000 classes in a SimCLR ablation: the fewest classes were best for iNat21 linear probes ($+2.4$ points), but the most classes were best for Places365 ($+3.9$).
They suggested that more homogeneous data makes the contrastive task harder and the features finer-grained, and cautioned that the experiment was small.
Goyal \etal~\cite{goyal2024scaling} show for CLIP that the best quality-filtering threshold cannot be chosen independently of the training compute, because the utility of repeated high-quality data decays.
For masked image modeling, Xie \etal~\cite{xie2023datascaling} found that 100 ImageNet classes and a random 10\% of the images of all 1,000 classes, at equal size, give almost the same fine-tuning performance.

Hammoud \etal~\cite{hammoud2024pretraining} normalize for compute 
across seven SSL methods and find in-distribution linear-probe accuracy rising monotonically with dataset diversity, however, they define pre-training diversity as the number of unique images, not the number of classes. 
They also find that adding images of classes outside the target distribution slightly hurts, and that scaling diversity does not close a distribution-shift gap. 
We find a depth effect across self-distillation, regularized joint-embedding, and masked-reconstruction objectives, at substantially larger training budgets, and evaluate frozen features, which, unlike full fine-tuning, does not let the downstream task compensate for differences in the representation.

\paragraph{Balancing long-tailed data distributions}
Regarding long-tailed data distributions in SSL methods, we find three lines of work: (1) works that examine robustness to imbalance directly, often in comparison to supervised methods; (2) works that propose adjustments to methods to improve performance on long-tailed data distributions, suggesting that there is a gap to balanced data; and (3) automated data curation to balance a dataset prior to training.
For (1), several works investigate how well SSL methods perform on long-tailed data distributions and most use the same design as ours at a smaller scale: a long-tailed and a balanced pre-training set with the same classes and a comparable number of images.
Kotar \etal~\cite{kotar2021contrasting} pre-train SwAV~\cite{caron2020swav} and MoCo~v2~\cite{chen2020mocov2} on ImageNet subsets whose class sizes grow linearly or exponentially and on balanced subsets of comparable size; on 20 end tasks they find no evidence that balanced pre-training is better, and the exponentially imbalanced subset scores 1.53\% higher on average.
Kang \etal~\cite{kang2021balanced} redistribute a similar number of ImageNet images over the same 1,000 classes from uniform to long-tailed and find for MoCo~\cite{he2020moco} the linear-probe accuracy of contrastive features stable, unlike that of supervised features.
Liu \etal~\cite{liu2022robustssl} likewise find SSL markedly more robust to dataset imbalance than supervised learning.
Jiang \etal~\cite{jiang2021selfdamaging} find SSL vulnerable to dataset imbalance mainly in per-class balanced-ness and few-shot transfer. Overall linear accuracy drops on CIFAR-10, but is on par on ImageNet-LT.
Xu \etal~\cite{xu2023learning} pre-train a MAE~\cite{he2022masked} on ImageNet-LT and a balanced counterpart (same classes and a similar number of images), and fine-tune both on iNaturalist 2018~\cite{vanhorn2018inaturalist}.
The long-tailed version is on par, or even slightly better, and the authors conclude that the number of training instances matters more than the label distribution.
These studies use contrastive or masked-image objectives with ResNet backbones or ViT with full fine-tuning, and ImageNet- or CIFAR-sized class sets.
We extend this study to recent SSL methods, using self-distillation (DINOv3~\cite{simeoni2026dinov3}, iBOT~\cite{zhou2022image}), regularized joint embedding (VISReg~\cite{wu2026visreg}) and masked reconstruction (MAE~\cite{he2022masked}), and larger data scale. 
Moreover, we evaluate on frozen features throughout and with a unified linear probing schema.

Regarding (2) method adjustments and (3) data curation, Assran \etal~\cite{assran2023hucp} provide important motivation: they show that a uniform cluster prior is implicitly present even in joint-embedding SSL objectives without an explicit clustering step, such as SimCLR~\cite{chen2020simple} and VICReg~\cite{bardes2022vicreg}, which makes these methods less suited to imbalanced data.
When these methods are trained on mini-batches drawn from only a few classes, ImageNet linear accuracy drops by up to 17.7 points, while MAE~\cite{he2022masked} and data2vec~\cite{baevski2022data2vec} are unaffected.
Methods for long-tailed SSL change the loss or the architecture: PMSN replaces the uniform target marginal with a power law~\cite{assran2023hucp}, a cosine temperature schedule lets Info-NCE alternate between instance and group discrimination~\cite{kukleva2023temperature}, SDCLR mines easily-forgotten samples through a pruned copy of the model~\cite{jiang2021selfdamaging}, and FASSL up-weights samples that are dissimilar to prototypes learned from the long-tailed data~\cite{lin2023fassl}.
These methods are evaluated on small benchmarks, and the gains are often a few points, \eg,
$+1.0$ point iNaturalist 2018 linear accuracy for PMSN with a power-law prior~\cite{assran2023hucp};
where \cite{govindarajan2024ppc}, in contrast, report slightly better long-tailed iNaturalist 2018 performance using a weak prior with MSN~\cite{assran2022msn} instead of PMSN's power-law prior (43.8\% \vs 41.8\% linear accuracy).
%
For automatic data curation, Vo \etal~\cite{vo2024clustering} propose hierarchical $k$-means with balanced sampling to approximate a uniform distribution over the support of the data in embedding space.
The method has been widely adopted for DINOv3~\cite{simeoni2026dinov3}, dino.txt~\cite{jose2025dinotxt}, SigLino~\cite{chaybouti2025siglino}, and for domain-specific pre-training, \eg, in digital pathology~\cite{chen2025pathology}, surgical and endoscopic video~\cite{lu2026scaling,dermyer2025endodino}, and underwater acoustics~\cite{hummel2025automated}.
However, isolating the effect of balance in Vo \etal is difficult.
The comparison is between a curated set of about 100M images and the raw pool of 743M images at equal training iterations, without a random subset of equal size, so balance and size co-vary.
Their most direct evidence for balance is a self-supervised model trained on ImageNet resampled to power-law class sizes, whose ImageNet linear accuracy drops from 82.7\% to 57.0\% as the power-law exponent grows from 0 to 2; where the size of the resampled sets is not reported.
We test whether their hierarchical k-means clusters can serve as label-free proxies for concepts (Suppl. \cref{sec:vo}), and whether keeping balance at coarse cluster levels while sampling deep at the finest level retains the benefit of depth (\cref{sec:vo_deep}).

\FloatBarrier


\section{Extended setup descriptions}\label{sec:extended_setup}
\subsection{Pre-training subset data description}\label{sec:subset_data_description}
\begin{figure*}[t]
    \centering
    \includegraphics[width=\textwidth]{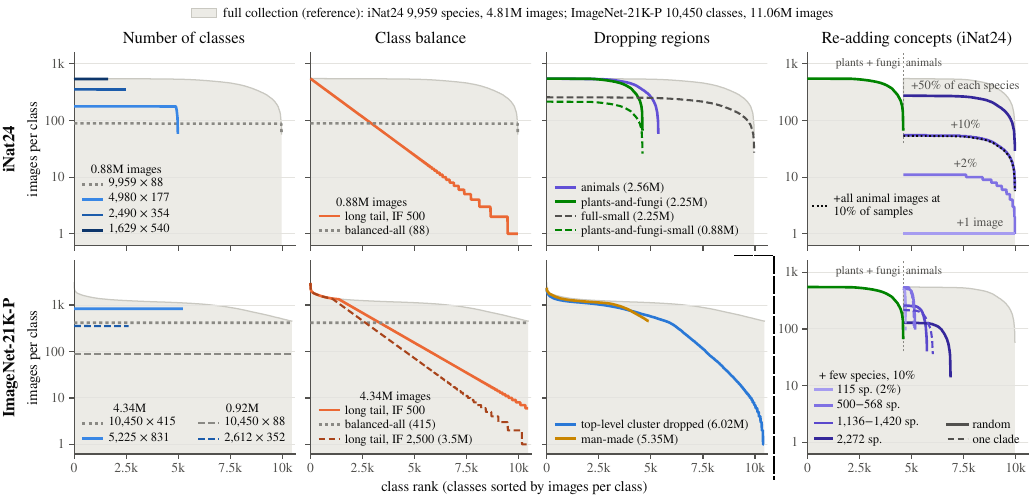}
    \caption{Images per class, sorted by class rank, for the main pre-training subsets. The gray area shows the full collection as reference.}
    \label{fig:new_classdists}
\end{figure*}

This subsection describes how we build the pre-training subsets from the iNat24 and ImageNet-21K-P training splits (Suppl.~\cref{tab:datasets}).
Suppl.~\cref{fig:new_classdists} plots the number of images per class against the class rank for the main subsets, with the full collection as reference.


\begin{table}[tbp]
\centering
\caption{Dataset overview. Test images of ImageNet-21K-P and iNat21 are their validation splits, which serve as our test sets: 50 images per class for ImageNet-21K-P and 10 images per species for iNat21. iNat21 is used only for evaluation: its training images are the fit set of the linear probe and of $k$-NN, and we score the 9,959 species it shares with iNat24.
The linear-probe hyperparameters are selected on a class-stratified 10\% of the respective training split, held out from a fit on the other 90\%, before the probe is refit on the whole training split (Suppl.~\cref{sec:ext_eval_desc}).}
\label{tab:datasets}
\resizebox{\columnwidth}{!}{
\begin{tabular}{llrc}
\toprule
  Dataset & Images (train / test) & Classes & Min--Max imgs\\
  & & &  per class (train)\\
\midrule
 ImageNet-21K-P~\cite{imagenet21k} & 11,060,223 / 522,500 & 10,450 & 451 - 2,997 \\
 iNat24~\cite{vendrow2024inquire} & 4,813,543 / no test split & 9,959 & 58 - 550 \\
 iNat21~\cite{vanhorn2021benchmarking} & 2,686,843 / 100,000 & 10,000 & 152 - 300 \\
\bottomrule
\end{tabular}
}
\end{table}

\paragraph{iNat24 subsets}
All iNat24 subsets are drawn from its 4,813,543 training images; within a species, images are drawn at random.
The collection holds 5,360 animal species with 2,562,375 images (53.2\% of all images) and 4,599 plant and fungus species with 2,251,168 images.

\textit{Number of classes.}
All class-count subsets have 879,748 images, the size of the long-tailed subset with $\mathrm{IF}{=}500$ (see \textit{Class balance} below), and differ only in how these images are spread over the species.
The \textit{balanced-all} subset gives each of the 9,959 species 88 or 89 images; the few species with fewer than 88 images (down to 58) contribute all of their images.
Its three runs use different draws of the images: the first two draw at random and independently of each other, the third preferably draws images that neither of the first two contains.
The \textit{half} subset spreads the same number of images over 4,980 species (176--177 each), drawn at random within each kingdom, so that the kingdom shares of the full collection are kept.
The \textit{quarter} subset uses 2,490 of the \textit{half} species (353--354 images each), drawn in the same way among the species with at least 354 images.
Since the \textit{quarter} species are nested in the \textit{half} species, the 4,979 species outside the \textit{half} subset are contained in neither of the two smaller subsets, only in the \textit{balanced-all} subset.
The 1,629-species subset has 540--541 images per species, close to the cap of 550 images per species in iNat24.
Too few of the \textit{quarter} species have that many images, so its species are not nested in the \textit{quarter} species but drawn at random from all 4,434 species with at least 540 images.
The grid of subsets in \cref{fig:design_plane} adds pairs at three further sizes: 1,245 species $\times$ 177 images and 622 $\times$ 354 at 0.22M images, 2,490 $\times$ 177 and 1,245 $\times$ 354 at 0.44M, and 4,980 $\times$ 354 (1.76M) and 9,790 $\times$ 177 (1.73M) at about 1.76M.
The 9,790 species are all species with at least 177 images; \cref{fig:design_plane} plots this subset in the column of all 9,959 species.
Up to 2,490 species, each set of species is contained in the next larger one: the 622 species are among the 1,245, and these among the 2,490 \textit{quarter} species.
The 4,980 species of the 1.76M subset with 354 images per species contain all \textit{half} species with at least 354 images; the remaining places are filled with species drawn at random within each kingdom from the other species with at least 354 images.

\textit{Dropping regions.}
The \textit{animals} subset contains all 2,562,375 images of the 5,360 animal species, the \textit{plants-and-fungi} subset all 2,251,168 images of the 4,599 plant and fungus species.
As size controls, \textit{full-small} draws 2.25M images at random from full iNat24 (the size of \textit{plants-and-fungi}; 53.2\% animal images, as in the full collection), and a second control draws 0.88M images at random from \textit{plants-and-fungi} (the size of the class-count subsets).

\textit{Re-adding concepts.}
All re-add subsets start from \textit{plants-and-fungi} and add animal images back (\cref{tab:drop_readd} and Suppl.~\cref{tab:drop_readd_abs}).
Spread over all 5,360 animal species, we add one image of every species (2.26M images in total), or 2\%, 10\% or 50\% of the images of every species (51k, 256k and 1.28M animal images; 2.30M, 2.51M and 3.53M images in total); the 2\% subset is drawn twice.
Concentrated, the same 2\% budget goes to 115 random animal species or to the 115 species of the moth superfamily Pyraloidea (about 445 images per species).
The same 10\% budget goes to 568, 1,136 or 2,272 random animal species (about 451, 225 and 113 images per species; each smaller list is contained in the larger ones), or to the species of one clade: the 568 macro-moth species, the 539 butterfly species, all 1,420 Lepidoptera species, or the 500 songbird species of Passerida (Passeriformes without the suboscines, the basal oscines and Corvides; 249k images, about 500 per species).
The 115 and 568 random species match the size of the Pyraloidea and macro-moth clades, so that a clade and a random set of species differ only in how closely their species are related; 1,136 and 2,272 double and quadruple the 568.
Two further subsets control for how often the animals are seen rather than how many distinct animal images there are:
full iNat24, sampled so that its 2.56M animal images make up only 10\% of the training samples and
the 10\% subset with every animal species repeated to 489 samples per epoch, which restores about the animal share of the full collection (54\% of the samples).
Finally, the 256k animal images of the 10\% subset are also used alone, without plants and fungi.

\textit{Class balance.}
The long-tailed subset follows the exponential profile of \cref{sec:datset_comp} with $n_{\max}=550$, the iNat24 cap, and $\mathrm{IF}=500$.
It has 879,748 images, 1 to 550 per species (median 25), and 205 images per effective species.
Its balanced counterpart with the same species and the same number of images is the \textit{balanced-all} subset.
For repeated runs, we redraw which species gets which rank.
The two single-kingdom pairs use the same profile within one kingdom: \textit{plants-and-fungi-lt} (4,599 species, 406,364 images) and \textit{animals-lt} (5,360 species, 473,579 images), again with 1 to 550 images per species (median 25) and 205 images per effective species.
Their balanced counterparts give each species of the kingdom 88 or 89 images.

\paragraph{ImageNet-21K-P subsets}
All ImageNet-21K-P subsets are drawn from its 11,060,223 training images; within a class, images are drawn at random.
991 of the 1,000 classes of ImageNet-1K~\cite{Russakovsky2015imagenet1k} are also classes of ImageNet-21K-P.
We use this membership to stratify class subsets: a subset with a quarter of the classes contains a quarter of the ImageNet-1K classes and a quarter of the remaining classes.

\textit{Number of classes.}
A small pair matches the depth of the iNat24 \textit{balanced-all} subset: 919,600 images as 10,450 classes $\times$ 88 images (\textit{balanced-all-small}) or 2,612 classes $\times$ 352 images (\textit{quarter-small}).
The 2,612 classes are drawn at random within the two strata; every class has at least 451 images, so no class is selected by its size.
A large pair has the size of the long-tailed subset with $\mathrm{IF}{=}500$ (4,342,812 images): 10,450 classes $\times$ 415--416 images (\textit{balanced-all-large}, which is also the balanced counterpart of that long tail) or 5,225 classes $\times$ 831 images (\textit{half-large}), drawn the same way.
A large quarter is not possible, as only 348 classes have the 1,663 images it would need.

\textit{Dropping regions.}
The \textit{man-made} subset drops the 5,561 classes of the living world and keeps all images of the remaining 4,889, mostly man-made classes (5.35M images; Suppl.~\cref{tab:manmade_composition}).
The living world consists of all classes below the WordNet~3.0 nodes for organisms (\texttt{n00004475}, which includes people), food (\texttt{n00021265} and \texttt{n07555863}, which cover dishes, drinks and produce), natural objects (\texttt{n00019128}, \eg, plant parts) and geological formations (\texttt{n09287968}), together with a buffer of 166 further classes.
The buffer classes are not below these nodes, but are so closely related to the living world that their images likely show it, \eg, \textit{bakery} (food), \textit{garden} (plants) and \textit{fishing} (animals).
We selected them by hand from the classes whose WordNet definition mentions a living thing:
for animals, riding gear (saddles, bridles), animal-drawn vehicles, equestrian sports, hunting and fishing, places that hold live animals (stables, cages, kennels, zoos), nests and webs, and body parts;
for plants, land defined by its vegetation (grassland, orchards, gardens) and structures that hold live plants (flowerpots, greenhouses, hedges);
for food, shops that sell it (bakeries, butchers, delicatessens, grocers).
Classes whose images show a material from animals or plants (wool, leather, wood, paper), a tool that acts on them (lawn mowers, fishing rods), tableware, or toys and statues of animals stay in the subset.
93\% of the kept images show man-made objects (WordNet's \textit{artifact} branch), the rest mainly activities, events and attributes (WordNet abstractions) and places.
The kept classes have 451 to 2,360 images each, in their original proportions, and include 513 of the 991 ImageNet-1K classes.

\begin{table}[tbp]
\centering
\caption{\textbf{Composition of the ImageNet-21K-P \textit{man-made} subset} and of the living world it drops, by WordNet branch. Each class is counted in one row.}
\label{tab:manmade_composition}
\footnotesize
\begin{tabular}{@{}lrr@{}}
\toprule
WordNet branch & Classes & Images \\
\midrule
\multicolumn{3}{@{}l}{\emph{Dropped: living world}} \\
animals                                        & 2,229 & 2.41M \\
plants                                         & 1,650 & 1.58M \\
fungi and other organisms                      &   141 & 0.13M \\
people                                         &   105 & 0.12M \\
food and drink                                 & 1,041 & 1.03M \\
natural objects and geological formations      &   229 & 0.25M \\
buffer (hand-selected, see text)               &   166 & 0.18M \\
total                                          & 5,561 & 5.71M \\
\midrule
\multicolumn{3}{@{}l}{\emph{Kept: \textit{man-made} subset}} \\
devices, containers and vehicles               & 2,713 & 2.96M \\
structures and buildings                       &   708 & 0.76M \\
commodities and coverings (\eg, clothing)      &   686 & 0.74M \\
other man-made objects (\eg, fabrics, decorations) &   449 & 0.49M \\
abstractions (\eg, activities, attributes)     &   252 & 0.31M \\
places, substances and other objects           &    81 & 0.09M \\
total                                          & 4,889 & 5.35M \\
\bottomrule
\end{tabular}
\end{table}

\textit{Class balance.}
The long-tailed subsets follow the exponential profile of \cref{sec:datset_comp} with $n_{\max}=2{,}997$, the size of the largest class.
Unlike on iNat24, classes are ranked by their size, not at random: ImageNet-21K-P has too few large classes to fill the head otherwise, and random ranks would require $n_{\max} \le 1{,}968$, shrinking the $\mathrm{IF}{=}500$ long tail from 4.34M to 3.30M images.
Frequent and rare classes are nevertheless interleaved: the 20 nearest classes of a rare class have only 1.5 times fewer images than those of a frequent class, although the rare classes themselves have 21 times fewer.
A class with fewer images than its rank asks for contributes all of its images, and the 991 ImageNet-1K classes, which are larger than average, are spread over the ranks so that they hold their class share of 9.5\% of the images.
With $\mathrm{IF}{=}500$, the long tail has 4,342,812 images, 6 to 2,983 per class (median 134), and 872 images per effective class; its balanced counterpart \textit{balanced-all-large} gives every class 415 or 416 images, and the two subsets share 2.07M images.
With $\mathrm{IF}{=}2{,}500$, the long tail has 3,504,988 images, 1 to 2,981 per class (median 60; 2,035 classes have at most five images), and 883 images per effective class; its balanced counterpart gives every class 335 or 336 images.
Both long tails have the same frequent classes and differ only in the steepness of the tail.
The second $\mathrm{IF}{=}500$ run uses the same number of images per class, but different images.

\paragraph{Further datasets}\label{app:further_datasets}
To test whether features learned from a subset carry beyond its label space, we use 15 other image sets: animals (CUB~\cite{wah2011cub}, Pets~\cite{parkhi2012cats}, Dogs~\cite{khosla2011dogs}), plants (Flowers~\cite{nilsback2008flowers}), 
remote sensing (EuroSAT~\cite{helber2019eurosat,helber2018introducing}, RESISC45~\cite{cheng2017resisc45}), galaxies (Galaxy10 DECaLS~\cite{leung_2024_10845026}), microscopy (PathMNIST~\cite{kather2019pathmnist}, BloodMNIST~\cite{acevedo2020bloodmnist}, TissueMNIST~\cite{ljosa2012tissuemnist}, PatchCamelyon~\cite{veeling2018pcam,bejnordi2017camelyon16}), other medical images (DermaMNIST~\cite{tschandl2018ham10000,codella2019isic2018}, OrganAMNIST~\cite{bilic2023lits,xu2019organmnist}, PneumoniaMNIST~\cite{kermany2018octpneumonia}), and
PartImageNet~\cite{he2022partimagenet}, the latter serving for segmentation along with Pets.
The MNIST-style sets are from MedMNIST~\cite{yang2023medmnistv2,yang2021medmnist}, in the $224{\times}224$ pixel version (MedMNIST+~\cite{doerrich2025medmnistplus}); we use the official training and test splits and leave the validation split unused.
We use the official train/test split where one exists: 
for EuroSAT and RESISC45 we use the splits of~\cite{neumann2019indomain}; Galaxy10, which has no split, is split 80/20 within each class with a fixed seed.

\subsection{Extended SSL architecture description}\label{sec:ext_ssl_arch}

\begin{table*}[tbp]
\centering
\small
\setlength{\tabcolsep}{4pt}
\caption{Pre-training hyperparameters of the four objectives (ViT-B/16,
224\,px, batch 4,096 on $8\times4$ GH200 in all cases). Learning rates are
the effective peak values after each method's batch-size scaling rule.
Iterations: length of the runs compared across methods in Tab.~2; DINOv3 runs
are continued to 200k--400k without any schedule change (constant learning
rate after warm-up). VISReg: the constant-learning-rate runs of Tab.~2; the long-tailed vs.\ balanced VISReg pair (\cref{fig:lt_bins}, \cref{tab:balance}) uses the earlier schedule (peak $7.07\cdot10^{-4}$, warm-up 1k, cosine to 0, 123k iterations, backbone weights).}
\label{tab:supp_arch_hparams}
\resizebox{\textwidth}{!}{%
\begin{tabular}{@{}lllll@{}}
\toprule
 & DINOv3 & iBOT & VISReg & MAE \\
\midrule
\multicolumn{5}{@{}l}{\emph{Backbone and views}} \\
Position embedding & RoPE, 4 register tokens & learned absolute & learned absolute & fixed sin-cos \\
Drop path & 0.1 & 0.1 & 0.1 & -- \\
Global crops & $2\times224$, scale 0.32--1 & $2\times224$, 0.32--1 & $2\times224$, 0.3--1 & $1\times224$, 0.2--1 \\
Local crops & $8\times96$, 0.05--0.32 & $10\times96$, 0.05--0.32 & $8\times96$, 0.05--0.3 & -- \\
Horizontal flip & no & yes & yes & yes \\
Photometric aug. & \multicolumn{3}{c}{color jitter, grayscale, blur, solarization} & none \\
Masking & $p{=}0.5$, block, 10--50\% & $p{=}0.5$, block, 10--50\% & -- & random, 75\% \\
\midrule
\multicolumn{5}{@{}l}{\emph{Objective}} \\
Head(s) & DINO: 262,144 prot.\ (MLP 8192/512) & shared, 8,192 prot. & MLP 2048-2048-$D$, BN & decoder $8\times512$ \\
        & iBOT: 98,304 prot.\ (MLP 4096/384) & & $D=256$ (iNat24) / 64 (IN-21k) & \\
Teacher targets & Sinkhorn-Knopp, 3 iter. & centering (mom.\ 0.9) & -- & -- \\
Teacher temperature & 0.04$\to$0.07 over 12k & 0.04$\to$0.07 over 40k & -- & -- \\
Teacher EMA momentum & 0.994 (constant) & 0.996$\to$1 (cosine) & -- & -- \\
Loss & DINO + iBOT + 0.1 KoLeo & CLS + patch (1\,:\,1) & $0.8\,\mathcal{L}_\mathrm{reg}+0.2\,\mathcal{L}_\mathrm{inv}$ & MSE, norm.\ pixels \\
\midrule
\multicolumn{5}{@{}l}{\emph{Optimization}} \\
AdamW $(\beta_1,\beta_2)$ & (0.9, 0.99) & (0.9, 0.999) & (0.9, 0.999) & (0.9, 0.95) \\
Peak learning rate & $4.0\cdot10^{-4}$ & $2.0\cdot10^{-3}$ & $5.0\cdot10^{-4}$ & $2.4\cdot10^{-3}$ \\
\quad scaling rule & $5\!\cdot\!10^{-5}\cdot4\sqrt{B/1024}$ & $1.25\!\cdot\!10^{-4}\cdot B/256$ & none & $1.5\!\cdot\!10^{-4}\cdot B/256$ \\
Warm-up & 12k & 15k & 12k & 12.5k \\
Schedule after warm-up & constant & cosine to $2\cdot10^{-6}$ & constant & cosine to 0 \\
Weight decay & 0.04 & 0.04$\to$0.4 (cosine) & 0.05 & 0.05 \\
Layer-wise LR decay & 0.98 (patch embed.\ $\times0.2$) & -- & -- & -- \\
Gradient clipping & 30 & 0.3 & -- & -- \\
Precision & bf16 & fp16 & bf16 & fp16 \\
\midrule
Iterations (images seen) & 100k-400k (0.41-1.64B) & 110k (0.45B) & 200k (0.82B) & 535k (2.19B) \\
Evaluated features & teacher CLS & teacher CLS & backbone CLS (EMA 0.9995) & encoder CLS \\
\bottomrule
\end{tabular}}
\end{table*}

All backbones are ViT-B/16~\cite{dosovitskiy2021image} at 224\,px, trained with a batch size of 4,096. iBOT (110 epochs of 1,000 iterations, 0.45B images) and MAE are evaluated at the end of their cosine schedules; VISReg is trained with a constant learning rate for 200k iterations (0.82B images) and evaluated with an exponential moving average of its weights; MAE, whose encoder processes only a quarter of the patches of one crop, is compared after the wall-clock time of 100k DINOv3 iterations on the same hardware (535k iterations, 2.2B images).
For DINOv3 we leave out the Gram-anchoring phase, and train the ViT-B directly with the pre-training recipe instead of distilling it from a larger model as for the released ViT-B.
Otherwise we keep each method's published recipe and will release the code. A summary can be found in Suppl.~\cref{tab:supp_arch_hparams}.

\paragraph{Checkpoints and runs of \cref{tab:depth_classcount}}
DINOv3 and VISReg are evaluated at each run's best checkpoint, selected on held-out training images like the probe settings (Suppl.~\cref{sec:ext_eval_desc}); iBOT and MAE are evaluated at the end of their cosine schedules, as described above.
On iNat24, the DINOv3 runs peak at 300k, 400k and 400k iterations (the three \textit{balanced-all} runs), 350k (\textit{half}) and 300k (\textit{quarter}).
On ImageNet-21K-P, the small DINOv3 runs peak at 250k iterations (\textit{balanced-all} and \textit{quarter}).
Note that, as an exception due to compute constraints, the large runs are evaluated at 100k iterations.
VISReg, trained with a constant learning rate, reaches its best score at the end of training (200k iterations), where the scores have leveled off.
The iNat24 \textit{quarter} species are a subset of the \textit{half} species, so in the iNat24 block \emph{classes in every subset} are the \textit{quarter} species.
The \textit{balanced-all} subsets trained on the classes only they contain with 88 images each (iNat24 and ImageNet-21K-P small) or 415 (ImageNet-21K-P large).
DINOv3 iNat24 \textit{balanced-all} is the mean over three runs; a second \textit{quarter} subset with independently drawn species reaches 62.5 ($+4.9$) on all classes (best checkpoint, 300k iterations).
The two ImageNet-21K-P large \textit{balanced-all} runs differ by 0.1 points; all other rows are single runs.

\subsection{Extended evaluation measures description}\label{sec:ext_eval_desc}
Our main measure is a linear probe; in some place we also report $k$-NN, this is explicitly mentioned.
Both use the frozen last-layer CLS features listed in Suppl.~\cref{tab:supp_arch_hparams}.
Every image is resized so that its shorter side is 257 pixels ($1.15 \times 224$), center-cropped to $224{\times}224$, and normalized with the ImageNet mean and standard deviation, without augmentation; training and test images are processed identically.

\paragraph{$k$-NN}

Each test image is assigned the majority label of its $k{=}20$ nearest neighbors in the fit set (uniform vote), by cosine similarity, found by brute-force search.
For iNat24 backbones, the fit set is all iNat21 training images and the test set is iNat21 val.
Suppl.~\cref{tab:fitfrac_knn} additionally scores the iNat24 training images, with leave-one-out $k$-NN within the iNat24 training set; although the models were trained on these images, the differences between subsets are the same as on iNat21 val.

\paragraph{Linear probe}

Comparing SSL methods by linear probing is not straightforward, because they do not share a common probing protocol.
iBOT~\cite{zhou2022image} follows DINO~\cite{caron2021emerging}: its released code concatenates the class tokens of the last four blocks for ViT-S, and the last class token with the average-pooled patch tokens of the last block for ViT-B/L.
DINOv2~\cite{oquab2024dinov2} trains the probe with SGD and random-resized-crop augmentation and reports the best validation accuracy over a grid of 13 learning rates, one or four output layers, and with or without average-pooled patch tokens; DINOv3~\cite{simeoni2026dinov3} uses the final class token and a grid of 15 learning rates and two weight decays.
For small fine-grained datasets, both fit a logistic regression on precomputed features instead.
We use one standardized protocol for all methods that is closer to how domain scientists use the frozen features of an SSL foundation model in practice: every image passes through the encoder once (preprocessed as above), and the probe is trained on the cached features.
This is much cheaper than the ImageNet-scale pipelines of iBOT and DINOv2/v3, which pass every image through the encoder again in every epoch to apply their crops and augmentations.

We fit a linear softmax classifier on frozen, standardized CLS features (z-scored with the mean and standard deviation of the fit set) with AdamW, a constant learning rate, and batch size 4,096.
Its learning rate ($3{\times}10^{-5}$ to $10^{-2}$, six values), weight decay ($10^{-4}$ or $10^{-1}$), and number of epochs (1, 2, 5, 10, 25 or 50) are chosen for every checkpoint separately, by macro-F1 on a class-stratified 10\% of the training split held out from a fit on the other 90\%; the chosen setting is then refit on the whole training split and scored once on the validation split.
For iNat24 backbones, the classifier is 10,000-way, fit on all 2.69M iNat21 training images and scored on iNat21 val (10 images per species).
\todo{[TODO: all iNat21 macro-F1 values average over all 10,000 iNat21 species, not over the 9,959 shared with iNat24 as setup.tex (``we evaluate on the 9,959 shared species'') and the caption of Suppl.~\cref{tab:datasets} say; the difference is $\leq$0.03 points. Decide on the wording.]}
For ImageNet-21K-P backbones, it is 10,450-way, fit on all 11.06M ImageNet-21K-P training images (at most 25 epochs) and scored on ImageNet-21K-P val (50 images per class).
We report macro-F1; scores for a set of classes, \eg, those a subset never saw, average the per-class F1 of the same classifier over the set.
The setting chosen is stable within a method: for DINOv3 it is a learning rate of $10^{-4}$ and weight decay $10^{-1}$ for most checkpoints, at the largest number of epochs.



\FloatBarrier

\section{Extended Experiments}\label{sec:ext_experiments}


\subsection{Fit Fraction}\label{sec:fit_size}

The corpus fit size (the number of labeled images) is known to have a drastic impact on downstream performance~\cite{caron2021emerging}. In Suppl.~\cref{tab:fitfrac_knn} we show that the performance gaps between the pre-training subsets remain consistent across fit dataset sizes.


\begin{table*}[tbp]
\centering
\scriptsize
\setlength{\tabcolsep}{3.2pt}
\caption{DINOv3 $k$-NN ($k{=}20$, cosine) scores with the fit set cut to 10 / 25 / 50\% of the images per species (drawn once with seed 0, identical for every checkpoint) and scored on all rows of the eval set. 100\% is equivalent to the standard protocol reported in Suppl.~\cref{sec:ext_eval_desc}.}
\begin{tabular}{lcccccccccccccccc}
\toprule
 & \multicolumn{4}{c}{iNat24 train, all species} & \multicolumn{4}{c}{iNat21 val, all species} & \multicolumn{4}{c}{iNat21 val, quarter species} & \multicolumn{4}{c}{iNat21 val, non-quarter species} \\
\cmidrule(lr){2-5}\cmidrule(lr){6-9}\cmidrule(lr){10-13}\cmidrule(lr){14-17}
Fit set & 10\% & 25\% & 50\% & 100\% & 10\% & 25\% & 50\% & 100\% & 10\% & 25\% & 50\% & 100\% & 10\% & 25\% & 50\% & 100\% \\
\midrule
\multicolumn{17}{l}{\emph{Step 99k}} \\
Balanced, 9,959 sp. (3 runs) & 23.6 & 29.1 & 32.9 & 36.5 & 20.9 & 26.8 & 31.0 & 34.8 & 34.6 & 42.0 & 46.5 & 50.7 & 23.4 & 29.7 & 34.1 & 37.9 \\
Half, 4,980 sp. & 25.7 & 31.3 & 35.1 & 38.6 & 22.7 & 29.0 & 33.1 & 37.0 & 37.3 & 44.6 & 49.0 & 53.0 & 25.1 & 31.6 & 36.1 & 39.9 \\
Quarter, 2,490 sp. & 29.0 & 34.7 & 38.5 & 42.1 & 25.8 & 32.3 & 36.5 & 40.3 & 42.6 & 49.5 & 53.4 & 57.1 & 28.0 & 35.0 & 39.2 & 42.9 \\
1,629 sp. & 29.8 & 35.7 & 39.6 & 43.2 & 26.5 & 33.0 & 37.4 & 41.1 & 41.5 & 48.8 & 53.3 & 57.2 & 29.1 & 35.9 & 40.3 & 44.2 \\
\quad\emph{Half $-$ balanced} & \emph{+2.0} & \emph{+2.2} & \emph{+2.2} & \emph{+2.2} & \emph{+1.8} & \emph{+2.2} & \emph{+2.1} & \emph{+2.2} & \emph{+2.7} & \emph{+2.6} & \emph{+2.5} & \emph{+2.3} & \emph{+1.7} & \emph{+1.9} & \emph{+2.0} & \emph{+2.0} \\
\quad\emph{Quarter $-$ balanced} & \emph{+5.3} & \emph{+5.6} & \emph{+5.6} & \emph{+5.6} & \emph{+4.9} & \emph{+5.5} & \emph{+5.5} & \emph{+5.5} & \emph{+8.1} & \emph{+7.5} & \emph{+6.9} & \emph{+6.3} & \emph{+4.6} & \emph{+5.3} & \emph{+5.1} & \emph{+5.1} \\
\quad\emph{1,629 sp. $-$ balanced} & \emph{+6.2} & \emph{+6.6} & \emph{+6.7} & \emph{+6.8} & \emph{+5.6} & \emph{+6.2} & \emph{+6.4} & \emph{+6.3} & \emph{+6.9} & \emph{+6.8} & \emph{+6.8} & \emph{+6.4} & \emph{+5.7} & \emph{+6.2} & \emph{+6.2} & \emph{+6.3} \\
\midrule
\multicolumn{17}{l}{\emph{Step 200k}} \\
Balanced, 9,959 sp. (3 runs) & 25.2 & 30.7 & 34.4 & 37.9 & 22.5 & 28.5 & 32.6 & 36.2 & 37.0 & 44.2 & 48.3 & 52.2 & 25.1 & 31.4 & 35.7 & 39.4 \\
Half, 4,980 sp. & 28.3 & 33.7 & 37.4 & 40.8 & 25.3 & 31.3 & 35.3 & 39.3 & 40.6 & 47.4 & 51.1 & 55.1 & 27.9 & 34.0 & 38.3 & 42.1 \\
Quarter, 2,490 sp. & 32.9 & 38.5 & 42.2 & 45.5 & 29.7 & 36.1 & 40.2 & 43.5 & 47.8 & 54.0 & 57.6 & 60.6 & 31.9 & 38.6 & 42.6 & 46.3 \\
1,629 sp. & 32.9 & 38.6 & 42.5 & 45.9 & 29.3 & 35.8 & 40.3 & 43.8 & 45.4 & 52.1 & 56.2 & 59.8 & 32.1 & 38.7 & 43.4 & 47.0 \\
\quad\emph{Half $-$ balanced} & \emph{+3.0} & \emph{+3.1} & \emph{+3.0} & \emph{+3.0} & \emph{+2.8} & \emph{+2.8} & \emph{+2.7} & \emph{+3.0} & \emph{+3.6} & \emph{+3.2} & \emph{+2.8} & \emph{+2.9} & \emph{+2.8} & \emph{+2.7} & \emph{+2.6} & \emph{+2.8} \\
\quad\emph{Quarter $-$ balanced} & \emph{+7.7} & \emph{+7.8} & \emph{+7.8} & \emph{+7.6} & \emph{+7.2} & \emph{+7.6} & \emph{+7.6} & \emph{+7.3} & \emph{+10.8} & \emph{+9.8} & \emph{+9.2} & \emph{+8.5} & \emph{+6.8} & \emph{+7.2} & \emph{+7.0} & \emph{+7.0} \\
\quad\emph{1,629 sp. $-$ balanced} & \emph{+7.6} & \emph{+8.0} & \emph{+8.1} & \emph{+8.1} & \emph{+6.9} & \emph{+7.3} & \emph{+7.7} & \emph{+7.6} & \emph{+8.4} & \emph{+8.0} & \emph{+7.9} & \emph{+7.6} & \emph{+7.0} & \emph{+7.4} & \emph{+7.7} & \emph{+7.6} \\
\midrule
\multicolumn{17}{l}{\emph{Step 300k}} \\
Balanced, 9,959 sp. (3 runs) & 25.7 & 31.0 & 34.6 & 38.0 & 22.9 & 28.9 & 32.7 & 36.4 & 37.7 & 44.5 & 48.5 & 52.2 & 25.6 & 31.8 & 35.8 & 39.4 \\
Half, 4,980 sp. & 28.6 & 33.9 & 37.5 & 40.8 & 25.6 & 31.6 & 35.6 & 39.1 & 41.4 & 47.9 & 51.4 & 55.0 & 28.2 & 34.4 & 38.5 & 41.9 \\
Quarter, 2,490 sp. & 31.9 & 37.4 & 41.0 & 44.3 & 28.9 & 35.1 & 39.2 & 42.6 & 47.5 & 53.3 & 57.0 & 60.0 & 30.8 & 37.4 & 41.7 & 45.1 \\
1,629 sp. & 31.8 & 37.5 & 41.2 & 44.6 & 28.7 & 35.0 & 39.2 & 42.7 & 44.4 & 51.0 & 55.1 & 58.5 & 31.4 & 37.8 & 42.3 & 45.9 \\
\quad\emph{Half $-$ balanced} & \emph{+3.0} & \emph{+2.9} & \emph{+2.9} & \emph{+2.8} & \emph{+2.7} & \emph{+2.7} & \emph{+2.8} & \emph{+2.7} & \emph{+3.7} & \emph{+3.5} & \emph{+2.9} & \emph{+2.8} & \emph{+2.6} & \emph{+2.6} & \emph{+2.6} & \emph{+2.5} \\
\quad\emph{Quarter $-$ balanced} & \emph{+6.3} & \emph{+6.5} & \emph{+6.4} & \emph{+6.3} & \emph{+6.0} & \emph{+6.1} & \emph{+6.4} & \emph{+6.2} & \emph{+9.9} & \emph{+8.8} & \emph{+8.5} & \emph{+7.8} & \emph{+5.2} & \emph{+5.6} & \emph{+5.9} & \emph{+5.6} \\
\quad\emph{1,629 sp. $-$ balanced} & \emph{+6.2} & \emph{+6.5} & \emph{+6.6} & \emph{+6.7} & \emph{+5.8} & \emph{+6.0} & \emph{+6.5} & \emph{+6.3} & \emph{+6.7} & \emph{+6.5} & \emph{+6.6} & \emph{+6.3} & \emph{+5.8} & \emph{+6.0} & \emph{+6.5} & \emph{+6.4} \\
\bottomrule
\end{tabular}

\label{tab:fitfrac_knn}
\end{table*}

\subsection{OOD evaluation}\label{sec:ood}

We test the generalization ability of the learned features for the different models on in domain, but unseen classes and far-OOD datasets as described in Suppl.~\cref{app:further_datasets}.
The models that perform better on iNaturalist also perform better on closely related datasets like Flowers and Pets.
We observe no consistent pattern over the 10 different far-OOD datasets, even for the model trained on the full dataset compared to the 880k image models, as can be seen in Suppl.~\cref{tab:farood_full_bal_quarter}.

\begin{table*}[tbp]
\centering\scriptsize\setlength{\tabcolsep}{3.5pt}
\caption{Near- and far-OOD transfer of DINOv3 backbones pretrained on iNat24 (99k iterations): \emph{full} subset vs.\ \emph{balanced-all} vs.\ \emph{quarter}.
Linear probe; fit on each set's training split; test macro-F1 (\%) on 4 near-OOD natural-image benchmarks and 10 far-OOD benchmarks (medical, microscopy, remote sensing, galaxy). Single run per row. Best per column in bold.}
\label{tab:farood_full_bal_quarter}
\resizebox{\textwidth}{!}{%
\begin{tabular}{l cccc @{\hspace{\tabcolsep}\vrule width 1.2pt\hspace{\tabcolsep}} cccccccccc}
\toprule
 & \multicolumn{4}{c@{\hspace{\tabcolsep}\vrule width 1.2pt\hspace{\tabcolsep}}}{Near-OOD} & \multicolumn{10}{c}{Far-OOD} \\
\cmidrule(lr){2-5}\cmidrule(lr){6-15}
Pretraining set & CUB & Pets & Dogs & Flowers & Blood & Derma & EuroSAT & Galaxy10 & OrganA & PCam & Path & Pneum. & RESISC45 & Tissue \\
\midrule
\emph{full} & \textbf{58.3} & \textbf{73.0} & \textbf{53.1} & \textbf{98.0} & 98.5 & 71.8 & 97.4 & 68.4 & 93.2 & \textbf{85.1} & \textbf{89.5} & 93.0 & \textbf{90.9} & 51.0 \\
\emph{balanced-all} & 48.2 & 64.2 & 43.7 & 94.3 & 98.7 & \textbf{73.5} & \textbf{97.7} & 67.2 & \textbf{94.2} & 84.6 & 87.5 & 92.6 & 89.9 & \textbf{53.4} \\
\emph{quarter} & 52.0 & 65.8 & 47.0 & 96.1 & \textbf{99.0} & 73.1 & 97.2 & \textbf{69.0} & 93.8 & 84.0 & 87.8 & \textbf{93.5} & 89.9 & 53.1 \\
\bottomrule
\end{tabular}}
\end{table*}


\subsection{Segmentation as downstream task}
\label{sec:segmentation}
To test whether the depth gain also holds for dense features, we evaluate the
\emph{balanced-all} and \emph{quarter} DINOv3 models (iNat24, 0.88M images,
300k iterations) on semantic segmentation of Pets~\cite{parkhi2012cats} and
PartImageNet~\cite{he2022partimagenet}. 
We report mean IoU (mIoU) and pixel accuracy (aAcc) in
Suppl.\ Tab.~\ref{tab:supp_seg}. The \emph{quarter} model leads by $+1.4$ mIoU
on Pets, in line with its classification gain on this dataset
(compare Suppl.~\cref{tab:farood_full_bal_quarter}). On PartImageNet, the two models
are on par (\emph{quarter} $+0.1$ points), in line with the observed weaker impact of depth under transfer and possibly also due to PartImageNet's coarser labels.

\begin{table}[t]
\centering
\small
\caption{\textbf{Downstream semantic segmentation.} DINOv3 pretrained on
iNat24 (0.88M images), 300k iterations, frozen backbone, probe as in~\cite{simeoni2026dinov3}. mIoU and overall pixel
accuracy (aAcc) in \%; small numbers: change of \emph{quarter} over
\emph{balanced-all}. Single runs.}
\label{tab:supp_seg}
\setlength{\tabcolsep}{4pt}
\begin{tabular}{lcccc}
\toprule
 & \multicolumn{2}{c}{Pets} & \multicolumn{2}{c}{PartImageNet} \\
\cmidrule(lr){2-3}\cmidrule(lr){4-5}
Pretraining set & mIoU & aAcc & mIoU & aAcc \\
\midrule
\emph{balanced-all} & 48.0 & 86.8 & 44.3 & 91.1 \\
\emph{quarter} & \textbf{49.4}{\scriptsize\,$+1.4$} & \textbf{87.3}{\scriptsize\,$+0.5$}
 & \textbf{44.4}{\scriptsize\,$+0.1$} & \textbf{91.2}{\scriptsize\,$+0.1$} \\
\bottomrule
\end{tabular}
\end{table}

\subsection{Extended re-add experiments}\label{sec:extended_readd_exp}

Suppl.~\cref{tab:drop_readd_abs} lists the absolute macro-F1 of every iNat24 subset that removes animals or adds them back: the region rows of \cref{tab:coverage}, all rows of \cref{tab:drop_readd}, and further subsets and controls, at multiple checkpoints (99k, 200k and 300k iterations).
Suppl.~\cref{tab:region_abs} gives the absolute numbers for the ImageNet-21K-P region row of \cref{tab:coverage}.

\begin{table*}[tbp]
\centering
\footnotesize
\setlength{\tabcolsep}{4pt}
\caption{\textbf{Absolute numbers for all iNat24 drop and re-add subsets} (DINOv3; extends the region rows of \cref{tab:coverage} and \cref{tab:drop_readd}).
Macro-F1 (\%) of the selected linear probe on iNat21 val over all species (All), the 5,360 animal species (Anim.) and the 4,599 plant and fungus species (P+F), at 99k, 200k and 300k iterations; empty cells: the run was not trained that far. Single runs.
\textit{full-small} draws 2.25M images at random from full iNat24 (the size of \textit{plants-and-fungi}).
Re-add rows add animal images to \textit{plants-and-fungi}, either a fraction of every animal species or a budget of 2\% or 10\% of all animal images concentrated in fewer species.
Exposure controls: $^{\dagger}$contains every animal image but gives the animals 10\% of the training samples (100k and 200k iterations); the repeated control repeats the animal images of the 10\% subset to 489 samples per species per epoch.
}
\label{tab:drop_readd_abs}
\begin{tabular}{@{}lrrrrrrrrrrr@{}}
\toprule
 & & Animal & \multicolumn{3}{c}{99k iterations} & \multicolumn{3}{c}{200k iterations} & \multicolumn{3}{c}{300k iterations} \\
\cmidrule(lr){4-6}\cmidrule(lr){7-9}\cmidrule(l){10-12}
Subset & Images & images & All & Anim. & P+F & All & Anim. & P+F & All & Anim. & P+F \\
\midrule
\multicolumn{12}{@{}l}{\emph{Full collection and whole regions removed}} \\
full iNat24 & 4.81M & 2.56M & 68.5 & 61.1 & 77.1 & 74.8 & 68.2 & 82.6 & 77.9 & 72.3 & 84.4 \\
\textit{full-small} (random) & 2.25M & 1.20M & 63.1 & 55.4 & 72.2 &  &  &  &  &  &  \\
\textit{animals} & 2.56M & 2.56M & 61.7 & 61.3 & 62.3 & 65.4 & 66.7 & 63.9 &  &  &  \\
\textit{plants-and-fungi} & 2.25M & 0 & 62.2 & 48.1 & 78.7 & 66.0 & 51.8 & 82.6 & 66.6 & 52.3 & 83.3 \\
\textit{plants-and-fungi}, random 0.88M & 0.88M & 0 & 54.4 & 40.5 & 70.7 &  &  &  &  &  &  \\
10\% of every animal species only & 0.26M & 0.26M & 40.3 & 36.6 & 44.7 &  &  &  &  &  &  \\
\midrule
\multicolumn{12}{@{}l}{\emph{\textit{plants-and-fungi} + animal images spread over all 5,360 animal species}} \\
+ 1 image of every species & 2.26M & 5k & 62.3 & 48.0 & 78.9 &  &  &  &  &  &  \\
+ 2\% of every species & 2.30M & 51k & 61.8 & 47.1 & 79.0 &  &  &  &  &  &  \\
+ 2\% of every species, second draw & 2.30M & 51k & 61.3 & 46.9 & 78.2 &  &  &  &  &  &  \\
+ 10\% of every species & 2.51M & 256k & 62.1 & 47.9 & 78.7 & 66.5 & 52.4 & 82.9 & 68.6 & 55.6 & 83.9 \\
+ 50\% of every species & 3.53M & 1.28M & 66.0 & 55.7 & 78.0 & 71.0 & 61.0 & 82.8 &  &  &  \\
\midrule
\multicolumn{12}{@{}l}{\emph{\textit{plants-and-fungi} + the same budget in fewer animal species}} \\
+ 2\% budget in 115 random species & 2.30M & 51k & 63.3 & 49.8 & 79.1 &  &  &  &  &  &  \\
+ 2\% budget in 115 Pyraloidea (moths) & 2.30M & 51k & 62.9 & 49.3 & 78.8 &  &  &  &  &  &  \\
+ 10\% budget in 2,272 random species & 2.51M & 256k & 63.8 & 50.9 & 78.8 &  &  &  &  &  &  \\
+ 10\% budget in 1,136 random species & 2.51M & 256k & 63.7 & 50.5 & 79.1 &  &  &  &  &  &  \\
+ 10\% budget in 568 random species & 2.51M & 256k & 64.6 & 52.3 & 79.1 & 69.4 & 57.7 & 83.1 & 71.4 & 60.7 & 83.9 \\
+ 10\% budget in 568 macro-moth species & 2.51M & 256k & 66.0 & 54.6 & 79.2 & 70.7 & 59.9 & 83.3 & 71.6 & 60.9 & 84.1 \\
+ 10\% budget in 539 butterfly species & 2.51M & 256k & 64.8 & 52.9 & 78.6 &  &  &  &  &  &  \\
+ 10\% budget in all 1,420 Lepidoptera & 2.51M & 256k & 64.7 & 52.8 & 78.6 &  &  &  &  &  &  \\
+ 10\% budget in 500 Passerida (songbirds) & 2.50M & 249k & 61.2 & 46.4 & 78.6 &  &  &  &  &  &  \\
\midrule
\multicolumn{12}{@{}l}{\emph{Exposure controls}} \\
all animal images at 10\% of the samples$^{\dagger}$ & 4.81M & 2.56M & 63.8 & 50.3 & 79.5 & 67.8 & 54.4 & 83.4 &  &  &  \\
+ 10\%, repeated to 489 samples per species & 2.51M & 256k & 56.5 & 44.2 & 70.9 &  &  &  &  &  &  \\
\bottomrule
\end{tabular}
\end{table*}

\begin{figure*}[tbp]
    \centering
    \includegraphics[width=0.95\linewidth]{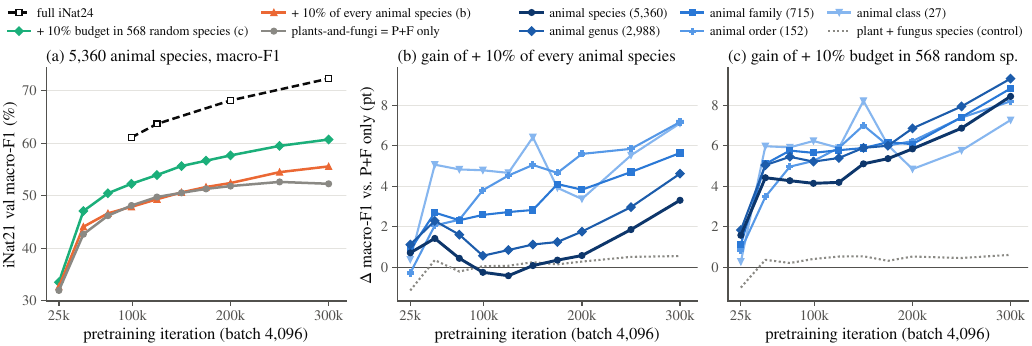}
    \caption{
      \textbf{Re-added animal images over training.}
    DINOv3, linear probe, iNat21 val, from 25k to 300k iterations; single runs.
    (a)~Macro-F1 on the 5,360 animal species for \textit{plants-and-fungi} alone (P+F only) and with 10\% of all animal images added back, either spread over all 5,360 animal species (about 48 images each) or concentrated in 568 random species (about 451 each); full iNat24 (dashed, from 99k) for reference.
    (b, c)~Change in macro-F1 relative to P+F only for the two re-add runs, per taxonomic level of the animal taxa (species predictions mapped to each level; number of taxa in the legend); dotted: the plant and fungus species, as a control.
    The thin spread barely changes species-level performance up to 200k iterations (it is even slightly behind P+F only at 100k--125k) but helps the coarser levels from early on; the concentrated budget helps every level throughout.
  }
    \label{fig:animal_readd}
\end{figure*}

\begin{figure}[!tbp]
  \centering
  \includegraphics[width=\linewidth]{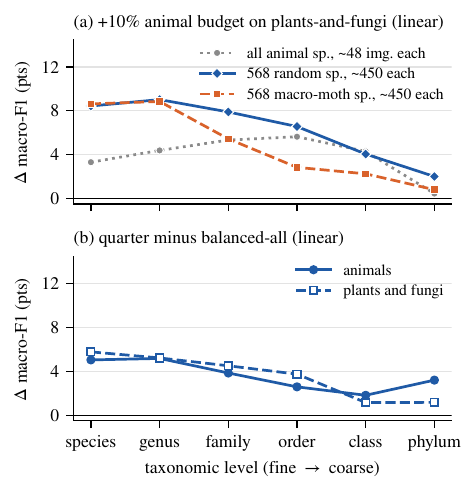}
  \caption{\textbf{Performance over different taxonomic levels.}
  DINOv3 species predictions on iNat21 val (linear probe) mapped to each taxonomic level; macro-F1 over that level's taxa.
  (a)~The same animal budget (10\% of all iNat24 animal images, $\approx$256k) added to the \textit{plants-and-fungi} subset (2.25M) in three ways; evaluated on the animal taxa, $\Delta$ relative to \textit{plants-and-fungi} at 300k iterations. Spread over all animal species, it helps the coarse levels (except at phylum) more than the species; put into 568 random species, it helps every level; put into 568 species of one order (macro-moths), it is as deep at the leaves but gains less from family level up.
  (b)~\textit{quarter} (2,490 species $\times$ 354) relative to \textit{balanced-all} (9,959 $\times$ 88; seed 0 of the three runs) at 200k iterations, on the animal and on the plant and fungus taxa: largest gains at species and genus.
  Single runs.
  }
  \label{fig:depth_levels}
\end{figure}

\textbf{Removing a region costs more with longer training.}
Without animals, the animal species fall 13.0 points behind the full collection at 99k iterations, 16.3 at 200k and 20.0 at 300k.
Without plants and fungi, the plant and fungus species fall 14.8 points behind at 99k and 18.7 at 200k.
The kept region profits from the smaller subset only early in training: the plant and fungus species of \textit{plants-and-fungi} are 1.6 points ahead of the full collection at 99k, level at 200k and 1.1 points behind at 300k; the animal species of \textit{animals} are 0.2 points ahead at 99k and 1.5 behind at 200k.
At equal size (\textit{full-small}, 2.25M images, 99k iterations), \textit{plants-and-fungi} trades 7.2 points on the animal species for 6.5 points on the plant and fungus species (all species: $-0.9$).

\textbf{A thin spread helps only late, a concentrated budget throughout.}
Compared with \textit{plants-and-fungi} at the same number of iterations, 10\% of every animal species changes macro-F1 on the animal species by $-0.2$, $+0.6$ and $+3.3$ points at 99k, 200k and 300k iterations; the same budget in 568 random species by $+4.1$, $+5.9$ and $+8.4$; and in 568 macro-moth species by $+6.5$, $+8.0$ and $+8.6$.
The control that contains every animal image, but shows animals in only 10\% of the training samples, gains less than the 568 random species ($+2.1$ at 100k, $+2.5$ at 200k).
How the animals are added hardly affects the plant and fungus species (78.0--79.5 at 99k), except in the repeated control (70.9), in which animals make up 54\% of the training samples, so the plant and fungus images are seen less often.

\begin{table}[!htbp]
\centering
\setlength{\tabcolsep}{4pt}
\caption{\textbf{Absolute numbers for the ImageNet-21K-P region row of \cref{tab:coverage}.} DINOv3, macro-F1 (\%) of the selected linear probe on the ImageNet-21K-P val split over all classes, the 5,561 living-world classes and the 4,889 man-made classes; 98k iterations. The iNat24 region rows are in Suppl.~\cref{tab:drop_readd_abs}.}
\label{tab:region_abs}
\footnotesize
\begin{tabular}{@{}lrrrr@{}}
\toprule
Subset & Images & All & Living world & Man-made \\
\midrule
full ImageNet-21K-P & 11.06M & 38.8 & 39.9 & 37.6 \\
\textit{man-made} & 5.35M & 36.2 & 34.6 & 38.1 \\
\bottomrule
\end{tabular}
\end{table}


\begin{table}[!htbp]
\centering
\footnotesize
\setlength{\tabcolsep}{3pt}
\caption{\textbf{Re-added animals by species group (iNat24, DINOv3).}
Linear-probe macro-F1 on iNat21 val over groups of animal species.
First row of each block: the subset without animals (absolute macro-F1); other rows: change against it when animal images are added to \textit{plants-and-fungi}, 10\% of all animal images in every row except the last.
\emph{Re-added moths}: the 568 macro-moth species of the moth budget; \emph{other Lepidoptera}: the remaining Lepidoptera, which receive no images in that subset; \emph{other arthropods}: arthropods except the Lepidoptera; \emph{other vertebrates}: vertebrates except the birds.
The songbird subset was trained only to 99k iterations. Single runs.}
\label{tab:readd_taxclass}
\resizebox{\columnwidth}{!}{%
\begin{tabular}{@{}lrrrrrr@{}}
\toprule
 & All & & Re-added & Other & Other & Other \\
Animal images added & animals & Birds & moths & Lepid. & arthrop. & vertebr. \\
\midrule
\multicolumn{7}{@{}l}{\emph{99k iterations}} \\
none (\textit{plants-and-fungi}) & 48.1 & 34.3 & 66.2 & 58.9 & 50.4 & 42.2 \\
10\% of every species & $-0.2$ & $-4.1$ & $-0.5$ & $-1.8$ & $+2.7$ & $+3.2$ \\
568 random species & $+4.1$ & $-1.0$ & $+7.7$ & $+5.6$ & $+6.4$ & $+5.9$ \\
568 macro-moth species & $+6.5$ & $+2.8$ & $+16.7$ & $+11.1$ & $+6.7$ & $+3.0$ \\
500 songbird species & $-1.7$ & $-5.2$ & $-0.6$ & $+0.4$ & $-0.8$ & $-0.1$ \\
all animal images (full iNat24) & $+13.0$ & $+8.8$ & $+15.9$ & $+14.9$ & $+16.5$ & $+12.3$ \\
\midrule
\multicolumn{7}{@{}l}{\emph{300k iterations}} \\
none (\textit{plants-and-fungi}) & 52.3 & 38.3 & 71.0 & 62.2 & 55.1 & 46.0 \\
10\% of every species & $+3.3$ & $-0.8$ & $+4.1$ & $+3.9$ & $+5.6$ & $+5.6$ \\
568 random species & $+8.4$ & $+3.7$ & $+12.4$ & $+11.8$ & $+10.7$ & $+8.4$ \\
568 macro-moth species & $+8.6$ & $+4.3$ & $+19.5$ & $+15.7$ & $+8.6$ & $+3.7$ \\
all animal images (full iNat24) & $+20.0$ & $+21.7$ & $+20.9$ & $+22.3$ & $+20.3$ & $+16.9$ \\
\bottomrule
\end{tabular}
}
\end{table}

\textbf{More species specific features are learned over time.}
Early in training, the animal species are recognized reasonably well even without any animal images, because general features learned from plants and fungi carry over.
Later, the model learns features specific to the concepts it sees, and the missing ones fall behind: without animals, the animal species almost stop improving after 200k iterations, while the full collection keeps improving (Suppl.~\cref{fig:animal_readd} and \cref{tab:drop_readd_abs}).
CUB shows the same: without animal images the model is only 1.3 points behind the full collection at 99k iterations (57.0 vs.\ 58.3), but 13.3 points behind at 300k (59.1 vs.\ 72.4).
Re-added animal images narrow this gap at different speeds: a budget concentrated in fewer species helps from early on, a thin spread only late in training.

\textbf{Which animal classes profit from re-added animals?}
Splitting the animal species into groups (Suppl.~\cref{tab:readd_taxclass}) shows where each way of re-adding helps.

The macro-moth budget makes the re-added moths as good as training on all animal images and strongly lifts the other Lepidoptera, which receive no images, but helps the vertebrates no more than the thin spread does.
The random budget instead helps nearly all groups.
After 300k iterations, both runs are equal on the animal species overall, with the moth budget ahead on the Lepidoptera and the random budget ahead on the other arthropods and other vertebrates, matching the picture over taxonomic levels (Suppl.~\cref{fig:depth_levels}a).


\subsection{Why a long tail leads on iNat24 but only ties on ImageNet-21K-P}\label{sec:ext_lt_exp}
Suppl.~\cref{tab:balance_more} complements Suppl.~\cref{tab:balance}: the iNat24 comparison after 300k iterations, long-tailed and balanced pairs built inside one kingdom, and attempts to rebalance a long tail during training.

A long tail concentrates its images in the frequent classes and thereby provides depth (\cref{sec:num_classes}).
Both datasets get about the same amount of it: their long-tailed subsets have 2.1 to 2.6 times as many images per effective class as their balanced counterparts (\emph{Depth} in Suppl.~\cref{tab:balance}).
What differs is how much this depth is worth.
On iNat24, the long tail gains about as much as a class-count subset of similar depth: with 205 images per effective species, it lies between the \textit{half} subset (177 images per species) and the \textit{quarter} subset (354) after 200k iterations (59.5, against 59.0 and 62.1).
On ImageNet-21K-P, depth helps little in general (\cref{tab:depth_classcount}): going from 88 to about 350 images per class gains DINOv3 5.2 points on iNat24 but only 0.3 on ImageNet-21K-P, and the \textit{half-large} subset, with nearly the depth of the IF\,500 long tail (831 vs.\ 872 images per class), gains $+0.1$, about as much as the long tail ($+0.2$).
The tie on ImageNet-21K-P is therefore what the small value of depth on this dataset predicts; we attribute that to its coarser and more varied classes (\cref{sec:num_classes}).
The per-class gains show the same (\cref{fig:lt_bins}): on both datasets the most frequent classes gain most, but on ImageNet-21K-P even they gain only about one point, and the rare classes are on par with the balanced model, whereas on iNat24 the gain carries over to species with only one or two images.

The two long tails are also built differently: on ImageNet-21K-P, classes are ranked by their size rather than at random (Suppl.~\cref{sec:subset_data_description}), so its frequent classes are those with the most images in the full dataset.
This does not explain the difference, because the class-count subsets, which draw their classes at random on both datasets, show the same gap between the datasets.


\begin{table}[!htbp]
  \centering
  \setlength{\tabcolsep}{3pt}
  \caption{\textbf{Comparison of long-tailed vs. balanced data distributions.}
  Long-tailed (IF\,500 and IF\,2,500) and balanced (\textit{balanced-all}) subsets with the same classes and the same number of images
  (iNat24: 1--550 images per species vs.\ 88; IN-21k IF\,500: 6--2,983 per class vs.\ 415; IN-21k IF\,2,500: 1--2,981 per class vs.\ 336).
  \emph{Depth}: images per effective class (subset size / exponentiated entropy of the class counts).
  Linear probe on iNat21 val or ImageNet-21K-P val;
  brackets: range over all pairs of an LT and a balanced run;
  ImageNet-21K-P at 98k iterations.
  Corresponding experiments on iNat24 per kingdom are listed in Suppl.~\cref{tab:balance_more}.
  }
  \label{tab:balance}
  \footnotesize
  \begin{tabular}{@{}llcccc@{}}
  \toprule
   & & Depth & \multicolumn{3}{c}{macro-F1} \\
  \cmidrule(l){4-6}
  Coll. & Setting & LT / Bal. & LT & Bal. & $\Delta$ \\
  \midrule
  iNat24 & DINOv3 99k (3 runs) & 205 / 88 & 57.1 & 55.1 & $+2.0$\,{\tiny[1.1, 2.6]} \\
    & DINOv3 200k (3 runs) & & 59.5 & 56.9 & $+2.6$\,{\tiny[1.5, 3.4]} \\
   & iBOT 110 ep. & & 54.9 & 49.3 & $+5.5$ \\
   & VISReg 123k & & 52.3 & 49.9 & $+2.4$ \\
  \midrule
  IN-21k & DINOv3 IF\,500 (2 runs) & 872 / 415 & 38.1 & 37.9 & $+0.2$\,{\tiny[0.1, 0.2]} \\
   & VISReg IF\,500 & & 36.7 & 36.6 & $+0.2$ \\
   & DINOv3 IF\,2,500 & 883 / 336 & 37.9 & 37.5 & $+0.4$ \\
  \bottomrule
  \end{tabular}
\end{table}

\begin{table}[!htbp]
\caption{\textbf{Extended long-tail results: a long tail is not worse than a balanced subset, and rebalancing it does not help.}
DINOv3, linear probe, macro-F1 (\%) on iNat21 val (iNat24 rows) and ImageNet-21K-P val (IN-21k rows); brackets: range over all pairs of an LT and a balanced run; iNat24 tilt: mean of 2 runs; IN-21k: tilt and 16k head single runs, compared with the mean of the 2 plain LT runs of Suppl.~\cref{tab:balance}.
\emph{Own species}: pairs built inside one kingdom (\textit{plants-and-fungi-lt}, \textit{animals-lt}), scored on that kingdom's species (plants and fungi: 4,599 species; animals: 5,360).
}
\label{tab:balance_more}
\centering
\footnotesize
\setlength{\tabcolsep}{3pt}
\resizebox{\linewidth}{!}{%
\begin{tabular}{llccc}
\toprule
Subset & Setting & LT & Bal. & $\Delta$ \\
\midrule
\multicolumn{5}{l}{\emph{Long-tailed vs.\ balanced, same images and classes}} \\
iNat24, 0.88M & DINOv3 300k (3 runs) & 60.3 & 57.6 & $+2.8$\,{\tiny[1.5, 3.6]} \\
iNat24 plants and fungi, 0.41M & DINOv3 99k, own species & 65.3 & 63.8 & $+1.4$ \\
iNat24 animals, 0.47M & DINOv3 99k, own species & 44.5 & 43.5 & $+0.9$ \\
\midrule
\multicolumn{5}{l}{\emph{Rebalancing the long tail, $\Delta$ vs.\ plain LT}} \\
iNat24, 0.88M & oversample to 550 views/species & \multicolumn{2}{c}{99k / 300k} & $-8.0$ / $-9.3$ \\
 & class-balancing SK tilt (2 runs) & \multicolumn{2}{c}{99k / 300k} & $+0.9$ / $-0.6$ \\
 & rank-matched SK prior & \multicolumn{2}{c}{99k} & $+0.1$ \\
IN-21k, 4.34M & class-balancing SK tilt & \multicolumn{2}{c}{98k} & $-0.2$ \\
 & 16k instead of 262k prototypes & \multicolumn{2}{c}{98k} & $0.0$ \\
\bottomrule
\end{tabular}}
\end{table}

\subsection{With coverage and depth fixed, which species should be deepened?}\label{sec:ext_effK}
Even at the same coverage and depth, we saw in our \emph{re-add} experiments (Suppl.~\cref{tab:drop_readd_abs}) that the gain depends on which species are deepened.
During our preliminary prototype analysis (see Suppl.~\cref{sec:prototype_analysis} for details) we noticed that different classes show different distributions in the learned prototypes in the DINO head of DINOv3.
We then checked if the tightness of the distribution of images of a certain class in the prototype space correlates with its performance impact.
We describe how spread out a species is for a model by its effective prototype count (effK): the number of prototypes over which the \textit{balanced-all} model effectively spreads the species' images (Suppl.~\cref{sec:prototype_analysis}).
We replaced each of the 2,490 \textit{quarter} species by one species among itself and its 20 nearest neighbors (class centroids of DINOv3 ViT-L features, same kingdom, at least 354 images), choosing the one with the highest or with the lowest effK, but only among species that the \textit{balanced-all} model recognizes about as well as the replaced one (per-species F1 within 5 points, no species can be chosen twice).
The two resulting subsets have the same budget, the same depth, nearly the same taxonomic composition, and equally difficult species (\textit{balanced-all} macro-F1 on them 53.7 vs.\ 55.2), but they differ in effK (median 47.6 vs.\ 30.9).
After 99k iterations, the \textit{low-effK} subset leads the \textit{high-effK} subset by $+3.1$ macro-F1 (59.9 vs.\ 56.8).
The lead is the same on the 5,523 species that neither subset contains ($+3.0$), so the choice of species changes the features in general, not only for the deepened species.
Without the difficulty constraint, both the effK gap (median 55.3 vs.\ 25.7) and the lead ($+7.0$; 61.4 vs.\ 54.4) are larger, but there the high-effK species are also the harder ones (\textit{balanced-all} macro-F1 on them 48.5 vs.\ 58.4), and the \textit{high-effK} subset gains nothing over the \textit{balanced-all} subset (54.6 vs.\ 55.1).
Across all five \textit{quarter} variants, the gain over the \textit{balanced-all} subset falls steadily with the median effK of the chosen species ($+6.4$, $+4.9$, $+4.1$, $+1.8$, $-0.6$ from lowest to highest effK), so depth helps most when spent on species that the model already resolves into few prototypes.
Each subset is a single run; \textit{balanced-all} is the mean of its 3 runs.

\subsection{Oversampling and reweighting}\label{sec:oversampling}
Two common remedies for a long tail are to rebalance the data, so that rare classes are seen as often as frequent ones, or to rebalance the objective; in DINOv3 the latter means changing how the Sinkhorn-Knopp (SK) step distributes each batch over the prototypes, which is where the hidden uniform cluster prior~\cite{assran2023hucp} acts.
We test both on the iNat24 long tail (IF\,500, 0.88M images, Suppl.~\cref{tab:balance}); neither improves on the plain long tail (Suppl.~\cref{tab:balance_more}).

\textbf{Oversampling repeats rare images and takes training away from the frequent species.}
We draw every species of the long-tailed subset equally often, and within a species every image equally often, so the run sees exactly the distinct images of the long tail, but with the class frequencies of \textit{balanced-all}.
Most of the training then goes to few images: species with fewer than 25 images hold 4\% of the images but receive half of the training samples, and species with at least 88 images receive 30\% of the samples instead of 84\%.
By 99k iterations, the only image of a single-image species has been seen about 40{,}000 times, while every image of the plain long tail has been seen about 460 times.
The oversampled run falls 8 to 10 points behind the plain long tail and 6 to 7 points behind \textit{balanced-all}, which has the same class frequencies but 88 distinct images per species.
Repeating an image is thus no substitute for a new one, and the samples taken from the frequent species are the ones that provide depth (\cref{sec:num_classes}).

\textbf{A non-uniform cluster prior or class reweighting gives no lasting gain.}
Assran \etal~\cite{assran2023hucp} replace the uniform prior by a power-law prior (PMSN), which gains 1.0 point over the uniform prior when pre-training on iNat18.
Our counterpart, a \emph{rank-matched SK prior}, prescribes how much of each batch every prototype receives: a fixed, skewed list of shares built from the class counts (mass $\propto n_c^{0.5}$ for each of the $K/C$ prototypes of a class, with a floor of about a tenth of the uniform share), with the largest shares given to the prototypes the teacher uses most.
The \emph{class-balancing tilt} instead weights each image in the SK step by the inverse frequency of its true class, so that every class carries the same total mass; it needs a label for every image and is therefore an oracle.
The prior changes macro-F1 by only $+0.1$ (single run).
The tilt leads early ($+0.9$ at 99k, mean of two runs) but falls behind later ($-0.6$ at 300k), and on ImageNet-21K-P it is level with the plain long tail at 98k, as is a 16 times smaller prototype head.
On ImageNet-21K-P, where we analyzed the prototype head, the tilt moves the allocation of prototypes a third to half of the way toward the balanced subset, but the backbone does not follow (Suppl.~\cref{tab:proto_head_backbone} and Suppl.~\cref{sec:prototype_analysis}).
As the tilt needs labels, a label-free reweighting is unlikely to do better; given its transient effect, we did not pursue label-free variants.

\subsection{Extended refuted explanations for the depth gain}\label{sec:ext_ablations}

\begin{table*}[tbp]
\centering
\footnotesize
\setlength{\tabcolsep}{4pt}
\caption{\textbf{Refuted explanations for the depth gain.} Each row names an alternative explanation, what it predicts, and a test of the prediction at the same training compute. DINOv3 on iNat24, iNat21 val macro-F1 (\%), linear probe.
Class-count subsets and easy species: 0.88M images, each run's best checkpoint (\textit{balanced-all} 300k--400k, \textit{quarter} 300k iterations), all species, \cref{tab:depth_classcount}.
Animal rows: macro-F1 over the 5,360 animal species only; the subsets of \cref{tab:drop_readd} and Suppl.~\cref{tab:drop_readd_abs} (plants and fungi plus animal images), 99k iterations.
Batch rows (all species, Suppl.~\cref{tab:batch_composition}): the same number of images seen, \ie, 200k iterations at batch 4096, 400k at batch 2048 and 100k at batch 8192; ``normal'' and batch 4096 \textit{balanced-all}: mean of 3 runs (seed 0 alone: $+5.4$ at 200k, $+4.2$ at 99k).
}
\label{tab:depth_controls}
\renewcommand{\arraystretch}{1.15}
\begin{tabular}{@{}p{2.6cm}p{5.2cm}p{5.5cm}l@{}}
\toprule
If the gain came from & we would expect & Test (same training compute) & Result \\
\midrule
more views per image & no gain when every image is seen equally often & class-count subsets, every image seen equally often: \textit{quarter} $-$ \textit{balanced-all} & $+5.2$ \\
& repeats as good as new images & animals at ${\approx}$54\% of the samples: 256k images, each repeated ${\approx}$10 times, vs.\ all 2.56M images (full iNat24) & 44.2 vs.\ 61.1 \\
\midrule
more distinct images, however spread & ten times more images to win & animals at 10\% of the samples: all 2.56M images vs.\ 256k images in 568 random species (each seen ten times as often) & 50.3 vs.\ 52.3 \\
\midrule
same-species images meeting in a batch & a larger gain when they are packed together & \textit{quarter} $-$ \textit{balanced-all}, normal $\rightarrow$ species-grouped batches / batch 8192 & $+5.2 \rightarrow +1.2$ / $+2.2$ \\
 & no gain at an equal number per batch & equal images per species per batch: \textit{half} at batch 4096 vs.\ \textit{quarter} at batch 2048; \textit{balanced-all} at batch 8192 vs.\ \textit{half} at batch 4096 & 59.0 vs.\ 63.9; 55.8 vs.\ 59.0 \\
 & a smaller gain with fewer images per batch & batch 2048 vs.\ 4096: \textit{quarter} $-$ \textit{balanced-all} after 0.41B / 0.82B images & $+4.3$ / $+5.1$ vs.\ $+4.0$ / $+5.2$ \\
\midrule
easy species in the smaller subsets & the \textit{balanced-all} model scoring them higher & \textit{balanced-all} model on \textit{quarter} species vs.\ on species only in \textit{balanced-all} & 57.6 vs.\ 57.3 \\
\bottomrule
\end{tabular}
\end{table*}

\begin{table}[tbp]
\centering
\setlength{\tabcolsep}{4pt}
\caption{\textbf{Impact of batch composition.}
Evaluation at the same amount of images seen (0.82B; 4096/100k and 2048/200k at 0.41B).
\emph{half sp./b}: a sampler that halves the number of distinct species per batch.
The learning rate scales with the square root of the batch size.
Small numbers: change in points over batch 4096 at 200k steps on the same subset.
}
\label{tab:batch_composition}
\scriptsize
\resizebox{\columnwidth}{!}{
\begin{tabular}{llrcc}
\toprule
 & & & \multicolumn{2}{c}{iNat21 val} \\
\cmidrule(lr){4-5}
Subset & Batch & Sp./batch & linear probe & $k$-NN \\
\midrule
\textit{balanced-all} & 4096, 200k & 3,357 & 56.9 & 36.2 \\
 & 4096, 200k, half sp./b & 1,678 & 54.5\,{\tiny$-2.3$} & 32.9\,{\tiny$-3.4$} \\
 & 2048, 200k & 1,851 & 56.4\,{\tiny$-0.5$} & 36.5\,{\tiny$+0.2$} \\
 & 2048, 400k & 1,851 & 58.8\,{\tiny$+1.9$} & 38.7\,{\tiny$+2.5$} \\
 & 8192, 100k & 5,584 & 55.8\,{\tiny$-1.0$} & 34.7\,{\tiny$-1.5$} \\
\midrule
 \textit{half} & 4096, 200k & 2,791 & 59.0 & 39.3 \\
 & 2048, 200k & 1,679 & 57.6\,{\tiny$-1.3$} & 38.5\,{\tiny$-0.8$} \\
 & 2048, 400k & 1,679 & 61.2\,{\tiny$+2.3$} & 41.9\,{\tiny$+2.7$} \\
\midrule
  \textit{quarter} & 4096, 200k & 2,010 & 62.1 & 43.5 \\
  & 4096, 100k & 2,010 & 59.1\,{\tiny$-3.0$} & 40.3\,{\tiny$-3.3$} \\
 & 4096, 200k, half sp./b & 1,004 & 55.8\,{\tiny$-6.3$} & 35.0\,{\tiny$-8.5$} \\
 & 2048, 200k & 1,398 & 60.6\,{\tiny$-1.4$} & 42.6\,{\tiny$-0.9$} \\
 & 2048, 400k & 1,398 & 63.9\,{\tiny$+1.8$} & 43.6\,{\tiny$+0.0$} \\
 & 8192, 100k & 2,397 & 58.0\,{\tiny$-4.1$} & 37.9\,{\tiny$-5.6$} \\

\bottomrule
\end{tabular}
}
\end{table}

We investigated potential explanations for the observed finding that, given coarse coverage, depth performs better than breadth.
We present our findings in tabular form in Suppl.~\cref{tab:depth_controls}, extended quantitative results for the batch composition experiments in Suppl.~\cref{tab:batch_composition}.

\section{Prototype analysis}\label{sec:prototype_analysis}

\begin{table}[tbp]
\centering\footnotesize\setlength{\tabcolsep}{3pt}
\caption{\textbf{The prototype head reflects coverage, but its allocation neither drives nor reveals the depth gain.}
DINOv3. Head: how the prototypes are allocated to classes (slots or regions on held-out images); backbone: $\Delta$ macro-F1 (points) of the linear probe between the two compared settings (IN-21k at 98k, iNat24 at 99k iterations). The IN-21k 16k head and tilt are single runs; the 16k head was trained on both the long-tailed and the balanced subset.}
\label{tab:proto_head_backbone}
\resizebox{\columnwidth}{!}{
\begin{tabular}{@{}p{0.35\columnwidth}p{0.40\columnwidth}p{0.17\columnwidth}@{}}
\toprule
Comparison & Head & Backbone \\
\midrule
\multicolumn{3}{@{}l}{\emph{Missing coverage: head and backbone change}} \\
\raggedright iNat24 without vs.\ with animal images & \raggedright animals get 0.3--0.4$\times$ their fair share & $-13.0$ (animals) \\
\midrule
\multicolumn{3}{@{}l}{\emph{Allocation levers: head changes, backbone does not}} \\
\raggedright IN-21k long-tailed vs.\ balanced & \raggedright frequent classes get 1.7$\times$ the slots of rare ones & $+0.2$ \\
\raggedright IN-21k 16k vs.\ 262k prototypes & \raggedright 78\% vs.\ 16\% of the prototypes distinct & $-0.1$ to $0.0$ \\
\raggedright IN-21k class-balancing SK tilt vs.\ plain & \raggedright allocation $\frac{1}{3}$--$\frac{1}{2}$ of the way to balanced & $-0.2$ \\
\midrule
\multicolumn{3}{@{}l}{\emph{Depth: backbone changes, head does not}} \\
\raggedright iNat24 \textit{quarter} vs.\ \textit{balanced-all} & \raggedright allocation changes by $\leq$10\% & $+4.0$ \\
\bottomrule
\end{tabular}
}
\end{table}

In DINOv3, the Sinkhorn-Knopp (SK) step balances how images are assigned to $K=262{,}144$ learned prototypes; this is where the hidden uniform cluster prior~\cite{assran2023hucp} acts.
We looked at the trained prototype heads and present preliminary results; a full analysis will follow in future work.
On held-out images, we count per class the prototypes it occupies (\emph{slots}) and the \emph{regions} of near-duplicate prototypes (cosine similarity $\geq 0.975$, following~\cite{govindarajan2024ppc}).
The \emph{effective prototype count} (effK) of a class is the exponentiated entropy of the weights of a von Mises-Fisher mixture over the fixed prototypes, fitted to the images of that class.

\textbf{Prototypes are not classes.}
The head groups images by whatever is stable in them, regardless of labels.
Many prototypes are near-duplicates (20k--50k regions among the 262k prototypes after 99k iterations), and within a genus the targets hardly separate the species.

\textbf{SK balances regions, not classes.}
All prototypes carry nearly the same mass over the training data, on long-tailed data as well, so a region of feature space receives prototypes in proportion to its share of the training images.
Rare classes among frequent neighbors share their prototypes, so the allocation per class stays nearly flat (ImageNet-21K-P, IF\,500: 150 times the images give 1.7 times the slots), whereas a concept that is missing as a whole receives much less (animals without animal images: 0.3--0.4 times their fair share).
This matches our finding that class imbalance costs little (\cref{fig:lt_bins}), while missing coverage is costly (\cref{sec:coverage}).

\textbf{The head follows the backbone, not the reverse.}
Head and backbone change together only when coverage changes (Suppl.~\cref{tab:proto_head_backbone}): changing the allocation, with a 16 times smaller head or a class-balancing tilt of the SK targets, leaves the backbone unchanged, whereas the depth gain hardly changes the allocation.
VISReg and MAE gain from depth without any prototypes (\cref{tab:depth_classcount}), so the head is not needed to explain the gain.
Head statistics thus reveal coverage, but not depth.

\textbf{effK hints at where depth pays off.}
effK is largely a property of the species (Spearman correlation 0.90 between the long-tailed and the balanced model), and deepening species with low effK helps most (Suppl.~\cref{sec:ext_effK}).

\section{Practical use with hierarchical clustering}\label{sec:vo}
In the following we show that the hierarchical clustering of Vo \etal~\cite{vo2024clustering} can serve as a source of proxy labels for unlabeled datasets, which makes our findings applicable to real-world situations.
Suppl.~\cref{sec:vo_re_add} shows the \emph{dropping-regions} experiment with clustering instead of using ground-truth labels, and Suppl.~\cref{sec:vo_explained} describes further details for the \emph{sample deep, not broad with clustering} experiment presented in \cref{sec:vo_deep}.

\subsection{Dropping regions with Vo et al. hierarchical sampling}\label{sec:vo_re_add}

\begin{table}[t]
\centering
\footnotesize
\setlength{\tabcolsep}{4pt}
\caption{\textbf{Removing a region by labels or by clustering.}
Change in macro-F1 (points) against the full ImageNet-21K-P (11.06M images) for DINOv3 at 98k iterations, linear probe, ImageNet-21K-P val.
\emph{Labels}: the living world is removed (5.35M images remain, as in \cref{tab:coverage}, \emph{man-made}).
\emph{Clustering}: one of the two top-level clusters of a hierarchical $k$-means~\cite{vo2024clustering} is removed (6.02M images remain).
Upper block: each drop scored on its own kept and removed classes (labels: 4,889 man-made and 5,561 living-world classes; clustering: 3,807 classes with $<10\%$ and 2,802 classes with $>90\%$ of their training images in the removed cluster, the 3,841 classes in between are not shown).
Lower block: the same classes scored under both drops.
}
\label{tab:vo_drop}
\resizebox{\columnwidth}{!}{
\begin{tabular}{@{}lcc@{}}
\toprule
 & \multicolumn{2}{c}{Region removed by} \\
\cmidrule(l){2-3}
Classes scored & labels & clustering \\
\midrule
classes the drop keeps    & $+0.5$ & $-0.4$ \\
classes the drop removes  & $-5.3$ & $-2.7$ \\
\midrule
\multicolumn{3}{@{}l}{\emph{The same classes under both drops}} \\
living-world classes both drops remove (1,980) & $-6.7$  & $-3.2$ \\
dog and wolf classes (59)                      & $-12.3$ & $-7.5$ \\
\bottomrule
\end{tabular}
}
\end{table}

Without labels, groups of similar images can still be found, namely by unsupervised clustering.
We use the hierarchical $k$-means of Vo \etal~\cite{vo2024clustering}.
It clusters image embeddings of a pre-trained model at several levels.
It was originally proposed to curate and balance large-scale unlabeled datasets, and has since been widely adopted~\cite{simeoni2026dinov3,jose2025dinotxt,chen2025pathology,lu2026scaling}.
To verify that its clusters can serve as label-free concepts, we check how well they reproduce the effect of dropping a region with ground-truth labels.
We embed ImageNet-21K-P with the official DINOv3 ViT-L/16 (pre-trained on LVD-1689M) and apply hierarchical $k$-means with five levels (10,000, 1,000, 100, 10 and 2 clusters).
We drop one of the two top-level clusters (5.04M images, mostly mammals, reptiles, insects, flowers, and sports) and keep the other (6.02M images, 60 of the 100 third-level clusters).
We train on all 6.02M kept images and compare against the full dataset (11.06M images).
For an additional size-matched comparison, we create two 1.80M subsets: once from the kept cluster only (up to 30.5k images per third-level cluster) and once from both clusters (up to 18.0k), both with the hierarchical sampling from~\cite{vo2024clustering}.

As in the label-based region drop, there is a gap in performance between kept and removed classes (Suppl.~\cref{tab:vo_drop}, upper block): compared with the full dataset, the removed classes lose 2.7 points and the kept ones 0.4.
This indicates that the clusters also define concepts or regions that play a role for coverage.
If a data curation pipeline drops or changes the weight of these clusters, this has an impact on coverage.
We compare the cluster drop with dropping the living world by labels (see also \cref{tab:coverage}), which removes a similar share of the images (5.71M vs.\ 5.04M).
Classes removed by the cluster drop (we count a class as ``removed'' if it keeps less than 10\% of its images) lose half as much as those removed by labels ($-2.7$ vs.\ $-5.3$ points).
This also holds when looking at the same set of classes (Suppl.~\cref{tab:vo_drop}, lower block): the 1,980 living-world classes that both drops remove lose 6.7 points without the living world, but only 3.2 without the cluster.
One reason is coverage: the label drop removes all organisms, whereas the cluster drop keeps birds, fish, marine invertebrates, fungi and trees; thus, when looking at it in terms of the iNaturalist taxonomic levels, the drop is more on phylum or class level than on kingdom level, and the closest kept relative in the subset is not as far away.
The smaller loss is not due to the up to 10\% of images that a class removed by clustering may keep: for the 592 living-world classes with more than 99\% of their training images in the removed cluster, the loss is still about half ($-3.4$ vs.\ $-6.5$).
Conversely, classes whose relatives are removed with them lose much more, even under the cluster drop.
The 59 dog and wolf classes lose 7.5 points ($-12.3$ by labels, which also removes the other mammals), and among the 40 removed third-level clusters, those farthest from every kept cluster lose most (Spearman correlation 0.49 between the similarity to the nearest kept cluster and the change). 
Taken together with the random class drops of \cref{tab:coverage}: removing random classes costs little or nothing, because almost every removed class keeps a close relative; removing a cluster costs a moderate amount, depending on its exact internal composition; removing a whole labeled region costs most.
Consistent with the generally lower gain by depth on ImageNet-21K-P, at equal size (1.80M images each), the kept classes gain only 0.3 points, while the removed classes lose 1.4 (overall $-0.4$).

Clusters are thus a usable stand-in for concepts when ensuring coverage, \ie, when making sure that every coarse region is represented, as in the deep-sampling experiment described next.
Before dropping or thinning a cluster, it might be beneficial to inspect its content manually.


\subsection{Implementation of deep sampling with hierarchical clustering}\label{sec:vo_explained}

\begin{table}[tbp]
\centering\footnotesize\setlength{\tabcolsep}{4pt}
\caption{\textbf{Deep sampling with clusters and with labels.}
DINOv3 on 0.88M iNat24 images, linear probe, iNat21 val macro-F1 (\%); small numbers: change in points over the balanced subset built the same way.
Depth: images per effective species.
Label-based \textit{balanced-all}: mean of three runs; all other rows: one run.}
\label{tab:vo_deep}
\begin{tabular}{@{}llccc@{}}
\toprule
Subsets by & Subset & Depth & 99k & 200k \\
\midrule
clusters & balanced & 97 & 54.1 & 56.0 \\
 & quarter & 142 & 57.3\,{\tiny$+3.2$} & 60.1\,{\tiny$+4.2$} \\
\midrule
labels & \textit{balanced-all} & 88 & 55.1 & 56.9 \\
 & \textit{quarter} & 354 & 59.1\,{\tiny$+4.0$} & 62.1\,{\tiny$+5.2$} \\
\bottomrule
\end{tabular}
\end{table}

This section describes how we built the two clustering-based subsets of \cref{sec:vo_deep}.
They mirror the label-based \textit{balanced-all} and \textit{quarter} subsets, with the clusters at the lowest level of the hierarchy in place of species.

\textbf{Clustering.}
We embed all 4,813,543 iNat24 training images (224\,px, class token) with the official DINOv3 ViT-L/16 pre-trained on LVD-1689M, \ie, a model that has not been trained on our subsets.
On these embeddings we run the hierarchical $k$-means of Vo \etal~\cite{vo2024clustering} with four levels of 10,000, 1,000, 100 and 10 clusters (cosine distance, 50 iterations per level, with their resampling steps on the upper three levels).
Each level clusters the centroids of the level below, so every lowest-level cluster has exactly one parent at each higher level.
The 10,000 lowest-level clusters stand in for the 10,000 species.
They are not species: a cluster contains a median of 5.0 effective species (exponentiated entropy of its species distribution), and the median species has only 45\% of its images in its largest cluster (normalized mutual information with the species labels 0.77).
We also clustered the embeddings of our own ViT-B trained on all of iNat24 and found its clusters much less species-pure (median 29.6 effective species per cluster, normalized mutual information 0.63), so we use the ViT-L, as Vo \etal~\cite{vo2024clustering} do with an external model.

\textbf{Balanced subset.}
The counterpart of \textit{balanced-all} spreads 879,748 images, the size of all our 0.88M subsets, evenly over all 10,000 lowest-level clusters: each cluster contributes at most 87 or 88 images, and only two clusters have fewer (minimum 68).
Because clusters and species do not coincide, the per-species counts are less even than in \textit{balanced-all} (median 90, 10th to 90th percentile 39 to 132 images per species), but all 9,959 species are present.

\textbf{Quarter subset.}
The counterpart of \textit{quarter} keeps a quarter of the lowest-level clusters (2,500) and samples the same 879,748 images from them, \ie, about 352 images per cluster.
We select the clusters with two rules that mirror the label-based subset.
First, as \textit{quarter} draws only from species with enough images, only clusters with at least 352 images are eligible (6,932 of 10,000).
Second, as \textit{quarter} draws its species stratified by kingdom, we enforce coverage one level up: each of the 1,000 second-level clusters keeps at least one of its lowest-level clusters, and otherwise a number proportional to its number of children (rounded, so that the total is 2,500), drawn at random among its eligible children.
98 second-level clusters have no eligible child; they keep their largest child anyway (115 to 351 images, 27k images in total), and the remaining clusters receive the missing 7k images.
Each kept cluster then contributes up to 355 or 356 images.
All 1,000 second-level, 100 third-level and 10 top-level clusters are represented.
Enforcing coverage only at the third level would have avoided the undersized clusters, but would have left 246 of the 1,000 second-level clusters without any image; we prefer a small imbalance between clusters to this loss of coverage.

\textbf{The clustering-based quarter is less deep than the label-based one.}
Since species spread over several clusters, keeping a quarter of the clusters does not keep a quarter of the species: 9,931 of the 9,959 species keep at least one image, with very uneven counts (median 54, 10th to 90th percentile 10 to 229 images per species).
In terms of the depth measure of \cref{tab:balance} (images per effective species), the clustering-based \textit{quarter} subset has 142 images per effective species, compared with 354 for the label-based one, while the two balanced subsets are close (97 and 88).
That the clustering-based subsets still reproduce most of the labeled gain (Suppl.~\cref{tab:vo_deep}) thus does not require clusters to match species; concentrating the budget on a quarter of the clusters already provides much of the benefit of depth.

\textbf{Training and evaluation.}
Both subsets are trained with the same DINOv3 recipe as all other iNat24 runs (ViT-B/16, batch 4096, one run each) up to 200k iterations and evaluated with the linear probe on iNat21 val (Suppl.~\cref{tab:vo_deep}).



\end{document}